\documentclass[letterpaper]{article} % DO NOT CHANGE THIS
\usepackage[preprint]{aaai2027}  % preprint option of the official style: authors shown, no AAAI copyright notice
\usepackage[hyphens]{url}  % DO NOT CHANGE THIS
\usepackage{graphicx} % DO NOT CHANGE THIS
\graphicspath{{Figures/}}
\usepackage{natbib}  % DO NOT CHANGE THIS AND DO NOT ADD ANY OPTIONS TO IT
\usepackage{caption} % DO NOT CHANGE THIS AND DO NOT ADD ANY OPTIONS TO IT
\usepackage{algorithm}
\usepackage{algorithmic}

\usepackage{newfloat}
\usepackage{listings}
\DeclareCaptionStyle{ruled}{labelfont=normalfont,labelsep=colon,strut=off} % DO NOT CHANGE THIS
\floatstyle{ruled}
\newfloat{listing}{tb}{lst}{}
\floatname{listing}{Listing}

\usepackage{booktabs}

\usepackage{amsfonts}
\usepackage{amsmath}
\usepackage{amssymb}
\usepackage{amsthm}
\newtheorem{proposition}{Proposition}
\newtheorem{lemma}{Lemma}
\theoremstyle{definition}

\newtheorem{remark}{Remark}
\usepackage{nicefrac}
\usepackage{enumitem}
\usepackage{microtype}\microtypesetup{protrusion=false}
\usepackage{multirow}

\usepackage{array}
\usepackage{tabularx}
\usepackage{ragged2e}

\title{Learning Which Mistakes Matter: Topology- and Repair-Aware Neural Large Neighborhood Search for Mixed-Integer Programming\thanks{Accepted at the 41st AAAI Conference on Artificial Intelligence (AAAI-27).}}
\author{
    Bojun Du\textsuperscript{\rm 2}\equalcontrib,
    Dailin Wu\textsuperscript{\rm 1}\equalcontrib,
    Hongyang Jia\textsuperscript{\rm 2},
    Qingchun Hou\textsuperscript{\rm 1},
    Ning Zhang\textsuperscript{\rm 2},
    Chongqing Kang\textsuperscript{\rm 2}
}
\affiliations{
    \textsuperscript{\rm 1}Zhejiang University\\
    \textsuperscript{\rm 2}Department of Electrical Engineering, Tsinghua University\\
    dubj24@mails.tsinghua.edu.cn, dailin.22@intl.zju.edu.cn, hy-jia@mail.tsinghua.edu.cn,\\
    qingchunhou@intl.zju.edu.cn, ningzhang@tsinghua.edu.cn, cqkang@tsinghua.edu.cn
}

\begin{document}

\maketitle

\begin{abstract}
Large Neighborhood Search (LNS) improves mixed-integer programming (MIP) solutions by unfixing binary variables and repairing the induced subproblem. Neural LNS methods learn this destroy policy from solver trajectories, but typically rely on bounded-hop graph neural networks (GNNs) and uniform imitation losses, overlooking global graph dependencies and the unequal repair consequences of variable-selection errors.
Thus, we propose \textbf{TRAIL-LNS}, a \textbf{T}opology- and \textbf{R}epair-\textbf{A}ware \textbf{I}mitation \textbf{L}earning framework for  \textbf{LNS}. 
TRAIL-LNS complements local GNN message passing with learnable, variable-level persistent-homology descriptors derived from the variable--constraint graph, enabling the destroy policy to capture long-range connectivity and component-merging patterns beyond bounded-hop aggregation. It further learns repair-aware scores that quantify the structural tightening caused by changing each candidate binary variable from its incumbent value. These scores reweight per-variable imitation errors, guiding the destroy policy away from mistakes that are likely to create hard-to-repair neighborhoods.
Across Set Covering, CFLP, and MIPLIB, TRAIL-LNS achieves the lowest mean final gap among the evaluated methods. On MIPLIB, a structurally diverse real-world benchmark, it reduces the gap from $3.62\%$ to $1.82\%$ and cuts the mean time to a $1\%$ gap by $17.9\%$ relative to LNS-GNN. These results show that global topology and repair-aware supervision provide complementary signals for learning solver-compatible destroy policies.
\end{abstract}

\section{Introduction}
\label{sec:intro}

Mixed-integer programming (MIP) serves as the cornerstone for modeling complex discrete decision-making problems across diverse domains, including production planning \citep{rivera2020production}, financial decision-making \citep{Longarela2016finance}, transportation dispatch \citep{hou2023generalize}, and energy system management \citep{wang2018mixed}. 
Despite its ubiquity, MIP is inherently NP-hard, making exact resolution notoriously difficult. Traditional exact methods suffer from exponential time complexity and frequently struggle to scale when confronted with large-scale or structurally heterogeneous real-world instances \citep{basu2023complexity}. Consequently, modern solvers increasingly rely on primal heuristics to rapidly discover high-quality feasible solutions under strict computational budgets, particularly in anytime settings where obtaining a certified optimal solution is practically intractable \citep{bestuzheva2023scip}.

Large Neighborhood Search provides a natural mechanism for such primal improvement. Given an incumbent feasible solution, LNS constructs a neighborhood by fixing most integer variables to their incumbent values and leaving a selected subset free. The resulting restricted sub-MIP is then re-optimized by an exact solver \citep{danna2005rins,hendel2022adaptive}. The effectiveness of LNS therefore depends heavily on the destroy policy. Unfixing too few variables restricts the search to shallow local moves, while unfixing poorly chosen variables wastes solver time on neighborhoods that are difficult to repair or unlikely to improve the incumbent. However, designing an effective destroy policy is particularly difficult for MIPs because variable interactions are mediated through sparse, heterogeneous, and often long-range constraint structures \citep{gasse2019exact,chen2023on,ye2025llmlns}.

Recent neural LNS methods address this challenge by learning the destroy policy from solver-generated improvement trajectories. In imitation-based neural LNS for MIP, the destroy step is formulated as a variable-selection problem: given a MIP instance and an incumbent solution, the policy predicts which integer variables should be unfixed, while the remaining variables are fixed and the induced sub-MIP is repaired by an exact solver~\cite{sonnerat2021lns,huang2023searching}. 
Since a MIP naturally induces a variable--constraint bipartite graph, neural LNS policies commonly encode this graph with a GNN and output one selection score for each integer variable~\cite{gasse2019exact,sonnerat2021lns,chen2023on}. The imitation labels are typically extracted from consecutive improving incumbents, indicating which variables change between two solver-found solutions. This graph-based imitation framework provides a flexible interface for learning destroy policies, but it also introduces two limitations.

The first limitation is a representation bottleneck. Standard message-passing GNNs encode the variable--constraint graph through a limited number of local aggregation steps, and therefore may miss long-range dependencies in the constraint structure. Yet in MIP LNS, the value of a destroy set is often determined by how selected variables interact across the global constraint graph, rather than by local coefficients alone. This limitation is consistent with known expressivity limits of message-passing GNNs~\cite{xu2019how,immonen2023rephine} and is particularly relevant for MILP representations~\cite{chen2023on}.

The second limitation lies in the imitation objective. Existing neural LNS methods usually train the destroy policy with a uniform per-variable loss, treating all selection errors as equally important~\cite{wu2021learninglns,sonnerat2021lns}. This is misaligned with solver-based repair: a wrong decision on a variable that strongly tightens its incident constraints can make the resulting sub-MIP much harder to repair than an error on a weakly coupled variable~\cite{salvagnin2025fix}. Therefore, neural LNS should not only predict which variables are likely to change, but also account for the different repair costs induced by different mistakes. 

To address these two limitations, we propose \textbf{TRAIL-LNS}, a topology- and repair-aware imitation-learning framework for neural LNS. The accompanying code and data are provided in the separate Code and Data Package. TRAIL-LNS preserves the standard destroy--repair interface, while enhancing imitation-based neighborhood selection with global topological information and repair-aware constraint sensitivity. The resulting policy remains solver-compatible and delegates the final sub-MIP repair to an exact solver.

We summarize the main contributions of this work as follows: 
\begin{itemize}[nosep]
    \item \textbf{MIP-conditioned topological destroy policy}. 
    We design a learnable persistent-homology encoder that attaches variable-level topological descriptors to the MIP bipartite graph. 
    These descriptors complement local GNN message passing with global structural information, enabling the destroy policy to better identify variables that shape high-quality LNS neighborhoods.
    
    \item \textbf{Repair-aware constraint sensitivity}. 
    We introduce a structural tightening score that measures how each candidate variable flip affects its incident constraint margins. 
    This score is converted into a variable-level error cost, guiding training toward repair-critical decisions that are more likely to affect sub-MIP reparability.

    \item \textbf{Solver-compatible empirical gains}. 
    TRAIL-LNS preserves the standard neural LNS destroy--repair interface and delegates repair to an exact solver. 
    Across the evaluated benchmarks, it achieves the best final solution quality and competitive primal-gap reduction speed among the compared neural LNS baselines, with consistent gains on heterogeneous MIP instances.
\end{itemize}

\section{Related Work}
\label{sec:relate_work}

\textbf{Neural LNS for MIP.}
LNS originated in constraint programming for vehicle routing~\cite{shaw1998lns}. Classical MIP primal heuristics such as RINS~\cite{danna2005rins}, local branching~\cite{fischetti2003localbranching}, and adaptive LNS~\cite{hendel2022adaptive} build neighborhoods around incumbents using hand-crafted rules. Neural LNS replaces these rules with learned destroy policies, typically by casting neighborhood selection as variable selection on the MIP bipartite graph. Early work learns variable partitions for sequential neighborhood search~\cite{song2020generallns}, while imitation-based LNS learns from local-branching demonstrations with a bipartite-GCN encoder and a per-variable BCE loss~\cite{sonnerat2021lns}. Subsequent methods improve this template through reinforcement learning~\cite{wu2021learninglns}, contrastive neighborhood learning~\cite{huang2023searching}, sampling-enhanced search~\cite{feng2025spl}, two-layer repair reduction~\cite{liu2025mixed}, or minimal-training supervised baselines~\cite{la2025supervised}. 
Despite these advances, two core design choices remain largely unchanged. First, most destroy policies still rely on local message passing over the MIP bipartite graph, which may miss long-range constraint dependencies~\cite{chen2023on,huang2026general}. Second, imitation training usually weights all variable-selection errors equally, ignoring their different effects on incident constraints. TRAIL-LNS addresses these limitations with topological variable encoding and repair-aware constraint sensitivity.

\paragraph{Topological graph representation.}
Persistent homology (PH) has recently become a principled way to inject global structural information into GNNs beyond local message passing. TOGL integrates PH features into GNN layers and shows expressivity beyond standard message-passing models~\cite{horn2021topological}. RePHINE further studies the expressivity of vertex- and edge-level filtrations and combines them into a stronger PH-based graph representation~\cite{immonen2023rephine}. More recent work improves the scalability and architectural integration of PH in graph learning. For instance, neural approximation methods estimate graph topological features efficiently~\cite{yan2022neural}, PH-guided pooling injects topological invariance into graph pooling~\cite{ying2024boosting}, and TopNets unifies persistent homology with topological neural networks and equivariant/continuous variants~\cite{pmlr-v235-verma24a}. These methods mainly target graph-level prediction, pooling, or standard node-level tasks. In contrast, TRAIL-LNS uses learnable PH filtrations as solver-facing variable representations, trained from incumbent-improvement trajectories and attached directly to destroy-policy logits.

\section{Preliminaries}
\label{sec:prelim}

\subsection{Mixed-Integer Programming.}
A mixed-integer program (MIP) is defined as
\begin{equation}
\min_{x \in \mathbb{R}^n} \; c^\top x 
\quad \text{s.t.} \quad 
Ax \le b,\; l \le x \le u,\; x_i \in \mathbb{Z},\; i \in \mathcal{I},
\label{eq:mip}
\end{equation}
where \(A \in \mathbb{R}^{m\times n}\), \(b \in \mathbb{R}^m\), \(c \in \mathbb{R}^n\), \(l,u \in (\mathbb{R}\cup\{\pm\infty\})^n\), and \(\mathcal{I}\subseteq\{1,\dots,n\}\) denotes the index set of integer variables. In our implementation, the learned destroy policy and constraint-sensitivity target are defined over $\mathcal{I}_{\mathrm{bin}}=\{i\in\mathcal I: l_i=0,\ u_i=1\}$. At each LNS repair step, binary variables outside the sampled destroy set are fixed to their incumbent values, while non-binary variables, when present, remain in the sub-MIP and are optimized by SCIP.

A feasible solution is any \(x\) satisfying all constraints, and the incumbent \(\hat{x}\) denotes the best feasible solution found so far. 
Given a reference solution \(x^\star\), we measure solution quality by the primal gap 
\(\mathrm{gap}(\hat{x},x^\star)=|c^\top \hat{x}-c^\top x^\star|/\max\{|c^\top \hat{x}|,|c^\top x^\star|\}\), 
which is the main performance metric used in Section~\ref{sec:exp}.

\subsection{Large Neighborhood Search for MIP.}
LNS~\cite{shaw1998lns,pisinger2010lns} improves an incumbent solution through an iterative destroy--repair process. 
At each iteration, the destroy step selects a subset \(U\subseteq\mathcal{I}_{\mathrm{bin}}\) of binary variables to unfix, while the remaining binary  variables are fixed to their incumbent values. 
The repair step then re-optimizes the induced sub-MIP with an exact solver, producing a new incumbent if an improved feasible solution is found. 
Classical MIP-LNS methods, such as RINS~\cite{danna2005rins} and local branching~\cite{fischetti2003localbranching}, define \(U\) using hand-crafted rules. 
Neural LNS~\cite{sonnerat2021lns,huang2023searching} instead learns this destroy policy: given the MIP data \((c,A,b,l,u,\mathcal{I}_{\mathrm{bin}})\) and the incumbent \(\hat{x}\), the policy outputs a score \(\hat{y}_i\in[0,1]\) for each binary variable, approximating \(\Pr[i\in U\mid \mathrm{MIP},\hat{x}]\). 
The unfixed set \(U\) is sampled from these scores, typically with a temperature-controlled sampling rule~\cite{sonnerat2021lns}, while the repair step remains delegated to an exact solver. 
The size of \(U\) controls the trade-off between neighborhood reach and sub-MIP difficulty, and is commonly adapted online according to whether recent repair steps improve the incumbent.

\subsection{MIP Bipartite Graph and Imitation Labels}
\label{subsec:bipartite_imitation}

We represent a MIP as a variable--constraint bipartite graph. The graph contains one node for each variable and one node for each constraint, with an edge between \(x_i\) and constraint \(j\) whenever \(A_{ji}\neq 0\). Edge attributes are the corresponding constraint coefficients, and node attributes include variable and constraint features such as objective coefficients, bounds, types, and incumbent information (Appendix~B).

We train the destroy policy by imitation from solver-generated incumbent trajectories. Given two consecutive improving incumbents \(\hat{x}^{(t)}\) and \(\hat{x}^{(t+1)}\), the label for binary variable \(i\) is
\[
y_i^{(t)} = \mathbf{1}\!\left[\hat{x}_i^{(t+1)} \neq \hat{x}_i^{(t)}\right], \qquad i\in\mathcal{I}_{\mathrm{bin}}.
\]
Thus, \(y_i^{(t)}=1\) indicates that variable \(i\) changes between two improving solutions and should be considered a candidate for unfixing. These labels provide the supervision signal for the destroy policy in Section~\ref{sec:method}.

\section{Method}
\label{sec:method}

\begin{figure*}[!htbp]
    \centering
    \includegraphics[
        width=1\linewidth,
    ]{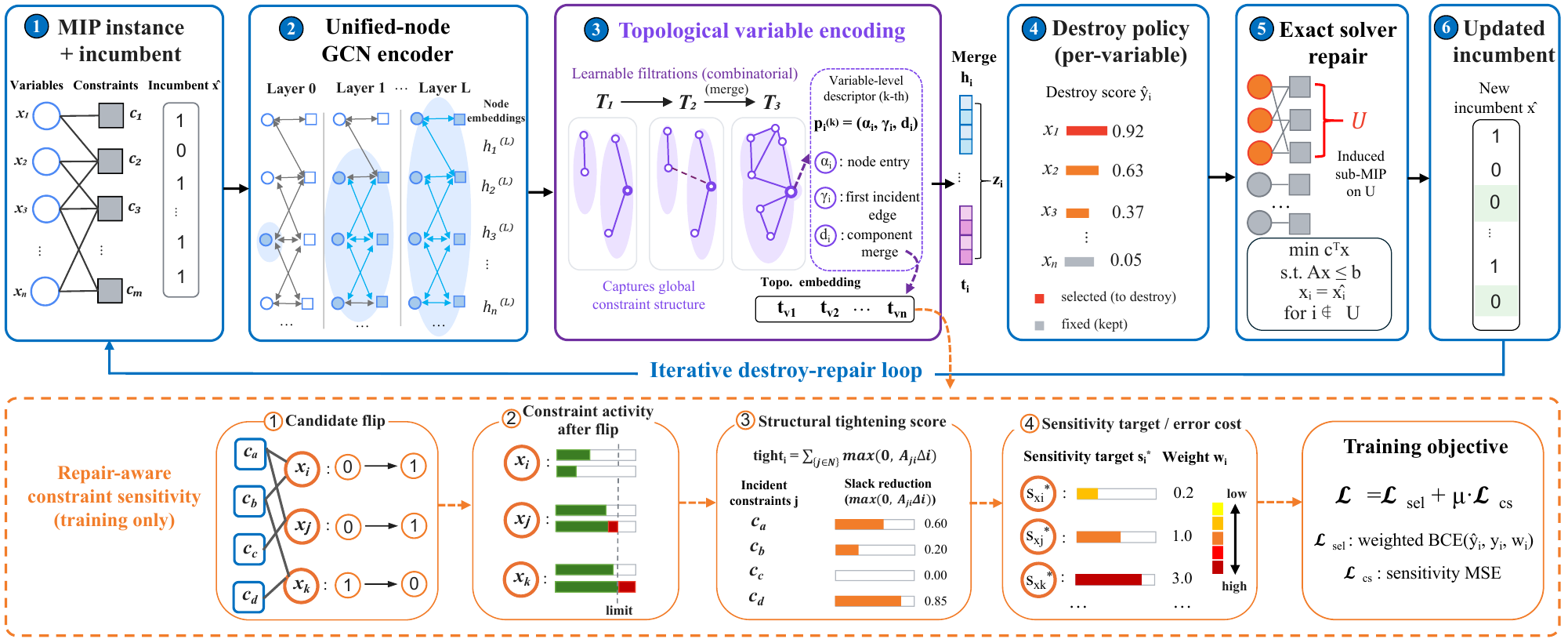}
    \caption{Overview of TRAIL-LNS.
    Top: inference pipeline. A MIP instance and incumbent (1) are encoded by a unified-node GCN (2), followed by a \emph{topological variable encoding} branch (3) that enriches each variable with global structural information to predict per-variable destroy scores (4); the selected variables are unfixed and repaired by an exact solver (5), yielding an updated incumbent (6).
    Bottom: during training only, a \emph{repair-aware constraint sensitivity} branch converts structural tightening effects into variable-level error costs, encouraging more reliable repair-critical decisions.
    }
    \label{fig:pipeline}
\end{figure*}

\subsection{Overview of the Framework}
\label{sec:method-overview}

Figure~\ref{fig:pipeline} illustrates the overall architecture of TRAIL-LNS.
Given a MIP instance and an incumbent solution \(\hat{x}\), we first construct the corresponding variable--constraint bipartite graph.
A unified-node GCN encoder then performs \(L\) rounds of message passing and produces a \(D\)-dimensional embedding \(h_v\) for each node \(v\in V\).
The node embeddings are passed to two complementary branches:
\begin{itemize}[nosep]
  \item The \textbf{topology branch} (Section~\ref{subsec:topological_encoding}) learns \(K_f\) scalar filtrations over nodes and edges from \(\{h_v\}\), computes persistent homology with Union-Find \citep{tarjan1975union}, and extracts a persistence descriptor \(p_v^{(k)}\in(0,1]^3\) for each node under each filtration. These descriptors are mapped to a topological embedding \(t_v\), which is concatenated with \(h_v\) to form \(z_v=[h_v;t_v]\) for destroy-policy prediction.
  \item The \textbf{constraint-sensitivity branch} (Section~\ref{subsec:repair_aware_cs}) uses the same representation \(z_v\) to predict a repair-aware sensitivity score \(\hat{s}_i\) for each binary variable. This score is trained against a structural tightening target and used to weight imitation errors during training. The branch is discarded at inference.
\end{itemize}
Section~\ref{sec:method-train} describes the resulting training objective and destroy--repair procedure.

% 4.2 base encoder
\subsection{Unified-Node GCN Encoder}
\label{sec:method-gcn}

Following the neural LNS setup of~\cite{sonnerat2021lns}, we use a unified-node GCN-style encoder over the MIP bipartite graph.
Each node is represented by a unified 34-dimensional feature vector \(x_k\in\mathbb{R}^{34}\), with details provided in Appendix~B. Edge coefficients are stored in a symmetric sparse adjacency matrix \(\mathbf{A}\in\mathbb{R}^{K\times K}\), where \(\mathbf{A}_{i,n+j}=\mathbf{A}_{n+j,i}=A_{ji}\).

Each node feature is first projected to a \(D\)-dimensional embedding,
\(h_k^{(0)}=W_{\mathrm{in}}x_k\), where \(W_{\mathrm{in}}\in\mathbb{R}^{D\times 34}\) and \(D=64\). We then apply \(L=5\) residual message-passing layers:
\begin{equation}
\begin{aligned}
h^{(\ell)} = \mathrm{LayerNorm}\Big(&h^{(\ell-1)} \\
  &+ \mathrm{Dropout}\big(
    \mathbf{A}\,\mathrm{MLP}_\ell(h^{(\ell-1)})
  \big)\Big),
\end{aligned}
\label{eq:gcn-round}
\end{equation}
where \(\mathrm{MLP}_\ell:\mathbb{R}^{D}\to\mathbb{R}^{D}\) is a two-layer ReLU MLP with hidden dimension \(D\), shared across all \(K=n+m\) nodes. The final embedding matrix \(H=h^{(L)}\in\mathbb{R}^{K\times D}\) contains variable embeddings in rows \(1,\dots,n\) and constraint embeddings in rows \(n+1,\dots,n+m\). This shared representation is used by both the topology and constraint-sensitivity branches.

% 4.3 TRAIL-LNS w/o RA
\subsection{MIP-Conditioned Topological Variable Encoding}
\label{subsec:topological_encoding}

\paragraph{Motivation.}
The GCN encoder of Section~\ref{sec:method-gcn} captures only bounded-hop neighborhoods, but the value of a destroy candidate often depends on its global role, such as whether it bridges distant constraint regions or remains weakly attached. We therefore augment each variable embedding with a learnable topological descriptor of its position in the bipartite graph, conditioned on the incumbent-aware GCN features. Prior PH-based GNN work (TOGL~\citep{horn2021topological}, RePHINE~\citep{immonen2023rephine}) targets graph- or node-classification with pooled persistence features; we instead localise per-filtration descriptors to each variable and train them by imitation from solver trajectories.

\paragraph{Learnable graph filtrations.}
Let \(H=\{h_v\}_{v\in V}\) denote the GCN node embeddings. We construct \(K_f\) learnable filtrations: for the \(k\)-th, node and edge values are
\begin{align}
f_V^{(k)}(v) &= \sigma\!\left(\mathrm{MLP}^{(k)}_V(h_v)\right), \quad v\in V, \label{eq:node_filtration}\\
\tilde f_E^{(k)}(\{u,v\}) &= \sigma\!\left(\mathrm{MLP}^{(k)}_E(h_u+h_v)\right), \quad \{u,v\}\in E, \label{eq:edge_filtration_raw}
\end{align}
where \(\sigma\) is the sigmoid; the symmetric \(h_u+h_v\) makes \(\tilde f_E\) endpoint-order invariant. To obtain a valid sublevel-set filtration we set
\begin{equation}
f_E^{(k)}(\{u,v\}) = \max\!\left\{\tilde f_E^{(k)}(\{u,v\}),\, f_V^{(k)}(u),\, f_V^{(k)}(v)\right\},
\label{eq:edge_filtration}
\end{equation}
ensuring every edge appears no earlier than its endpoints. As the threshold rises, each new node starts a connected component (its birth). An edge joining two components ends the younger one (its death). Its persistence is the difference between the death and birth thresholds.

\paragraph{Per-variable topological descriptors.}
For each filtration we compute persistent homology on the filtered bipartite graph and localise the persistence information to each node. For node \(v\) under filtration \(k\),
\begin{equation}
p_v^{(k)} = \big(\alpha_v^{(k)},\, \gamma_v^{(k)},\, d_v^{(k)}\big) \in (0,1]^3,
\label{eq:pvk}
\end{equation}
where \(\alpha_v^{(k)} = f_V^{(k)}(v)\) is the entry time, \(\gamma_v^{(k)} = \min_{\{u,v\}\in E} f_E^{(k)}(\{u,v\})\) the first-incident-edge time, and \(d_v^{(k)} = f_E^{(k)}(e_v^\star)\) the death time of \(v\)'s component. Concretely, at a merge edge \(e\) unifying components \(C^-, C^+\) with birth times \(b(C^-)\le b(C^+)\) (where \(b(C)=\min_{v'\in C} f_V^{(k)}(v')\)), the younger \(C^+\) dies by the elder rule~\citep{edelsbrunner2002persistence}. We let \(e_v^\star\) be the first such edge at which \(v\in C^+\), and set \(d_v^{(k)}=1\) (the filtration upper bound) for nodes whose component never dies. Although nodes that die together share \(d_v^{(k)}\), their \(\alpha_v^{(k)}\) and \(\gamma_v^{(k)}\) values differ through the incumbent-aware embeddings, so \(p_v^{(k)}\) still distinguishes them; using \(K_f>1\) filtrations provides complementary views.

\paragraph{Aggregation and selection head.}
The descriptors from all filtrations are concatenated and mapped to a topological embedding, combined with the GCN embedding, and fed into the selection head:
\begin{align}
t_v &= \mathrm{MLP}_{\mathrm{topo}}\!\left(p_v^{(1)},\ldots,p_v^{(K_f)}\right) \in \mathbb{R}^{D_{\mathrm{topo}}}, \label{eq:topo_embedding}\\
z_v &= [h_v;\,t_v], \label{eq:topo_concat}\\
\hat y_i &= \sigma\!\left(\mathrm{MLP}_{\mathrm{sel}}(z_i)\right), \quad i\in\mathcal{I}_{\mathrm{bin}}. \label{eq:selection_logit}
\end{align}

\paragraph{Computation and differentiability.}
The triples are computed in \(\mathcal{O}(K_f|E|\alpha(|V|))\) time via Union-Find. The combinatorial selections (which vertex enters first, which is the first incident edge, which merge absorbs \(v\)'s component) are non-differentiable, but the descriptor values are direct copies of \(f_V^{(k)}\) and \(f_E^{(k)}\) at those selected indices, which are differentiable in the filtration parameters. Following the selection-based PH gradient scheme of TOGL~\citep{horn2021topological} and RePHINE~\citep{immonen2023rephine}, autograd routes gradients through the selected entries, giving a piecewise-differentiable map smooth almost everywhere with respect to the filtration parameters; we use no straight-through estimators. The branch augments variable representations only and leaves the solver-side repair unchanged.

% 4.4 RA
\subsection{Repair-Aware Constraint Sensitivity}
\label{subsec:repair_aware_cs}

\paragraph{Motivation.}
Binary variables outside the destroy set are fixed to the incumbent,
so different selection errors carry different repair costs: an error
on a variable that strongly tightens its incident constraints yields
a much harder sub-MIP than one on a weakly coupled variable. We
encode this asymmetry as a repair-aware sensitivity signal that
re-weights training. Realising this idea requires two ingredients:
a structural quantity that measures how much each candidate flip
tightens its incident constraints, and a mechanism that turns this
quantity into per-variable error costs without disturbing the rest
of training.

\paragraph{Structural tightening score.}
We first construct the structural quantity. We assume linear rows are
in standard form \(Ax\leq b\) (\(\geq\) and equality rows converted by
sign reversal or paired inequalities). Let \(\hat{x}\) be the current
incumbent. For each binary \(i\in\mathcal{I}_{\mathrm{bin}}\), the flip
direction is
\begin{equation}
\Delta_i = 1 - 2\hat{x}_i \in \{-1,+1\}, \label{eq:flip_direction}
\end{equation}
and flipping \(i\) changes row \(j\)'s left-hand side by
\(A_{ji}\Delta_i\); a positive change reduces slack and tightens the
row. A negative change increases slack and contributes zero to the score. Aggregating slack reduction over incident constraints gives
\begin{equation}
\mathrm{tight}_i = \sum_{j:(i,j)\in E} \max\!\left(0,\, A_{ji}\Delta_i\right), \label{eq:tightening_score}
\end{equation}
so larger \(\mathrm{tight}_i\) indicates variables whose selection
errors more strongly affect sub-MIP reparability. To use this score
as a training signal, we normalize it to a bounded target
\begin{equation}
s_i^\star = 1 + \lambda\, \frac{\mathrm{tight}_i}{\max_{i'\in\mathcal{I}_{\mathrm{bin}}}\mathrm{tight}_{i'} + \epsilon} \in [1, 1+\lambda], \label{eq:cs_target}
\end{equation}
with \(\lambda>0\) controlling the sensitivity range and \(\epsilon>0\)
preventing division by zero (\(\lambda=1\) in all experiments).

\paragraph{Sensitivity head and error costing.}
With the target \(s_i^\star\) defined, the second ingredient is a head
that learns to predict it and feeds the prediction back as a per-variable
error cost. A small head on \(z_i\) from Eq.~\eqref{eq:topo_concat}
predicts
\begin{equation}
\hat{s}_i = 1 + \lambda\cdot \sigma\!\left(\mathrm{MLP}_{\mathrm{cs}}(z_i)\right) \in [1, 1+\lambda], \label{eq:cs_prediction}
\end{equation}
trained against \(s_i^\star\) by
\begin{equation}
\mathcal{L}_{\mathrm{cs}} = \frac{1}{|\mathcal{I}_{\mathrm{bin}}|}\sum_{i\in\mathcal{I}_{\mathrm{bin}}} (\hat{s}_i - s_i^\star)^2. \label{eq:cs_loss}
\end{equation}
The predicted sensitivity then re-weights the imitation BCE through a
stop-gradient $\mathrm{sg}(\cdot)$, so that the weights enter the
selection loss as fixed per-variable costs:
\begin{equation}
w_i = \mathrm{sg}(\hat{s}_i),\qquad \mathcal{L}_{\mathrm{sel}} = \frac{1}{|\mathcal{I}_{\mathrm{bin}}|}\sum_{i\in\mathcal{I}_{\mathrm{bin}}} w_i\, \mathrm{BCE}(\hat{y}_i, y_i), \label{eq:repair_aware_selection_loss}
\end{equation}
yielding the full training objective
\begin{equation}
\mathcal{L} = \mathcal{L}_{\mathrm{sel}} + \mu\, \mathcal{L}_{\mathrm{cs}},
\label{eq:total-loss}
\end{equation}
in which $\mu$ balances the two terms.

The stop-gradient in~\eqref{eq:repair_aware_selection_loss} is essential
to this construction: it cleanly separates how $\theta_{\mathrm{cs}}$ is
shaped from how the selection head is supervised, and prevents a bias
that would otherwise sabotage the intended re-weighting.

\begin{proposition}[Stop-gradient decoupling and bias]
\label{prop:cs-decouple-main}
Let $\theta_{\mathrm{cs}}$ denote the parameters of
$\mathrm{MLP}_{\mathrm{cs}}$.
\begin{itemize}
\item[(i)] \emph{(Decoupling.)} Under the stop-gradient
in~\eqref{eq:repair_aware_selection_loss},
$\nabla_{\theta_{\mathrm{cs}}}\mathcal{L}_{\mathrm{sel}}=0$; hence
$\theta_{\mathrm{cs}}$ is shaped exclusively by $\mathcal{L}_{\mathrm{cs}}$.
\item[(ii)] \emph{(Bias without stop-gradient.)} If the stop-gradient
is removed, the joint stationary point of $\hat s_i$ in
$\mathcal{L}=\mathcal{L}_{\mathrm{sel}}+\mu\,\mathcal{L}_{\mathrm{cs}}$
satisfies
\begin{equation}
\hat s_i^{\,\mathrm{joint}}
\;=\; s_i^\star \;-\; \frac{\mathrm{BCE}(\hat y_i, y_i)}{2\mu},
\label{eq:biased-stationary}
\end{equation}
i.e.\ $\hat s_i$ is biased below the structural target by an amount
proportional to the per-variable BCE error and inversely proportional
to $\mu$.
\end{itemize}
\end{proposition}

\begin{remark}
Part~(i) keeps the regression signal clean: $\hat s_i$ is driven only
by the structural target, which together with the bounded range
$s_i^\star\in[1,1+\lambda]$ (the boundedness result in Appendix~A) yields a
well-posed regression problem. Part~(ii) is the decisive observation:
since $\mathrm{BCE}(\hat y_i, y_i)$ is large precisely on variables
the policy mispredicts, removing the stop-gradient would push
$\hat s_i$ \emph{down} most aggressively on exactly those
variables---reducing their imitation weight $w_i$ instead of raising
it, the opposite of the intended repair-aware re-weighting. Proofs
are in Appendix~A.
\end{remark}

\subsection{Training and Inference}
\label{sec:method-train}

\paragraph{Training.}
We train TRAIL-LNS by imitation following~\cite{sonnerat2021lns}: for each training instance, SCIP~\cite{maher2016pyscipopt} collects \(K_{\mathrm{sol}}\) improving incumbents, and the flip label \(y_i^{(t)}=\mathbf{1}[\hat{x}_i^{(t+1)}\neq \hat{x}_i^{(t)}]\) supervises the selection head; the constraint-sensitivity target \(s_i^\star\) follows Eq.~\eqref{eq:cs_target}. We minimise the combined objective~\eqref{eq:total-loss} with Adam~\cite{kingma2015adam}, exponential learning-rate decay, gradient clipping, and early stopping on validation AUC. Hyperparameters are listed in Appendix~B.

\paragraph{Inference.}
The trained policy is plugged into the standard destroy--repair loop. At iteration \(t\), the encoder produces destroy probabilities \(\{\hat{y}_i\}_{i\in\mathcal{I}_{\mathrm{bin}}}\) via Eq.~\eqref{eq:selection_logit}; an unfixed set \(U_t\) of size \(\lceil r_t|\mathcal{I}_{\mathrm{bin}}|\rceil\) is sampled by the repeated-competition rule of~\cite{sonnerat2021lns} with temperature \(\tau\), and SCIP re-solves the resulting sub-MIP. The destroy ratio resets to \(r_0\) on improvement and grows by factor \(\alpha_r\) otherwise. Filtering, sampling, optimization details, and the LNS pseudocode are in Appendix~A.

% \FloatBarrier

\section{Experiments}
\label{sec:exp}

\subsection{Experimental setup}
\label{sec:exp-setup}

\paragraph{Benchmarks.}
We evaluate TRAIL-LNS on three benchmarks of increasing structural diversity:
synthetic \textbf{Set Covering (SC)}~\cite{balas2009set}, \textbf{OR-Library CFLP}~\cite{beasley1990orlib}, and \textbf{MIPLIB~2017}~\cite{gleixner2021miplib2017}.
SC is a homogeneous synthetic testbed, CFLP introduces a different but still problem-structured constraint family, and MIPLIB spans heterogeneous real-world MIPs from multiple application domains.
Dataset construction and splits are given in Appendix~C.

\paragraph{Baselines.}
We compare TRAIL-LNS against five baselines and one ablation.
\textbf{SCIP}~\cite{bestuzheva2023scip} is the default exact-solver baseline.
\textbf{LNS-Random} uniformly samples the unfixed set without replacement, using the same adaptive size rule as the neural policies, and repairs the sub-MIP with SCIP.
\textbf{LNS-GNN}~\cite{sonnerat2021lns} is the neural LNS baseline using a bipartite-GCN encoder, without our topology or constraint-sensitivity branches.
\textbf{CL-LNS}~\cite{huang2023searching} is the contrastive-learning neural LNS baseline for large-neighborhood selection.
\textbf{LLM-LNS}~\cite{ye2025llmlns} uses the published evolved neighborhood-selection heuristic with adaptive neighborhood-size control.
\textbf{TRAIL-LNS w/o RA} is the topology-only ablation, which removes the repair-aware constraint-sensitivity objective; all variants retain the same SCIP-based sub-MIP repair procedure. \textbf{TRAIL-LNS} is the full method.

\paragraph{Metrics.}
We report three primal metrics: mean primal gap over time, time to reach a target primal gap, and final primal gap at the time budget.
Headline final-gap results are averaged over multiple random seeds and reported as mean $\pm$ std.
The primal gap follows the definition in Section~\ref{sec:prelim}; the reference objective $x^\star$ is the dataset best-known value where available, and a Gurobi~\cite{gurobi} solution otherwise.
All methods are run under an inference budget of $T=500$\,s per instance.
Treatment of unreached targets, reference-solver settings, and hardware/software details are given in Appendices~B and~D.

% \FloatBarrier
\subsection{Main results}
\label{sec:exp-main}

\paragraph{Overall pattern.}
TRAIL-LNS achieves the lowest mean final primal gap on all three benchmarks under the $500$\,s budget.
Performance improves consistently from LNS-GNN to TRAIL-LNS w/o RA and then to the full TRAIL-LNS model. Overall, TRAIL-LNS achieves lower final gaps and faster primal-gap reduction than the evaluated neural-LNS baselines.
We organize the results around three findings and then examine the repair-aware effect of constraint sensitivity.
Additional per-time-point results are provided in Appendix~D.

\begin{table}[!htbp]
  \centering
  \small
  \setlength{\tabcolsep}{1pt}
  \begin{tabular}{l c c c}
    \toprule
    Method & SC & CFLP & MIPLIB \\
    \midrule
    SCIP        & $9.30 \pm 0.77\%$  & $81.86 \pm 0.003\%$ & $6.90 \pm 1.06\%$ \\
    LNS-Random  & $7.21 \pm 0.88\%$  & $9.26 \pm 0.13\%$  & $4.96 \pm 1.82\%$ \\
    LNS-GNN     & $7.77 \pm 0.83\%$  & $5.02 \pm 0.31\%$  & $3.62 \pm 0.34\%$ \\
    LLM-LNS     & $10.02 \pm 0.65\%$ & $\underline{2.42 \pm 0.53\%}$ & $6.78 \pm 1.32\%$ \\
    CL-LNS      & $7.12 \pm 0.18\%$  & $7.37 \pm 0.40\%$  & $4.69 \pm 0.85\%$ \\
    \shortstack[l]{TRAIL-LNS\\w/o RA} & $\underline{6.56 \pm 0.09\%}$ & $2.73 \pm 1.06\%$ & $\underline{2.65 \pm 0.64\%}$ \\
    TRAIL-LNS  & $\mathbf{5.87 \pm 1.10\%}$ & $\mathbf{2.20 \pm 0.68\%}$ & $\mathbf{1.82 \pm 0.61\%}$ \\
    \bottomrule
  \end{tabular}
  \caption{Final primal gap on three benchmarks at $T=500$\,s, reported as mean $\pm$ std over multiple random seeds with each run weighted equally (lower is better). Best values are in bold and second-best values are underlined in each column.}
  \label{tab:main_final}
\end{table}

\paragraph{Finding 1: TRAIL-LNS improves final solution quality.}
Table~\ref{tab:main_final} reports the final primal gap at $T=500$\,s across multiple random seeds.
TRAIL-LNS achieves the lowest mean gap on all three benchmarks: $5.87\%$ on SC, $1.82\%$ on MIPLIB, and $2.20\%$ on CFLP, compared with $7.77\%$, $3.62\%$, and $5.02\%$ for LNS-GNN.
The ablation results show additive gains from the two components.
On MIPLIB, the topology branch reduces the mean gap from $3.62\%$ to $2.65\%$, and adding repair-aware (RA) training further reduces it to $1.82\%$.
On SC, the corresponding reduction is from $7.77\%$ to $6.56\%$ and then to $5.87\%$.
The same monotonic improvement also holds on CFLP, where the sequence is $5.02\%$, $2.73\%$, and $2.20\%$.
Compared with the added CL-LNS baseline, TRAIL-LNS reduces the mean final gap from $7.12\%$ to $5.87\%$ on SC, from $7.37\%$ to $2.20\%$ on CFLP, and from $4.69\%$ to $1.82\%$ on MIPLIB.

\begin{figure*}[!htbp]
  \centering
    \includegraphics[width=0.33\linewidth]{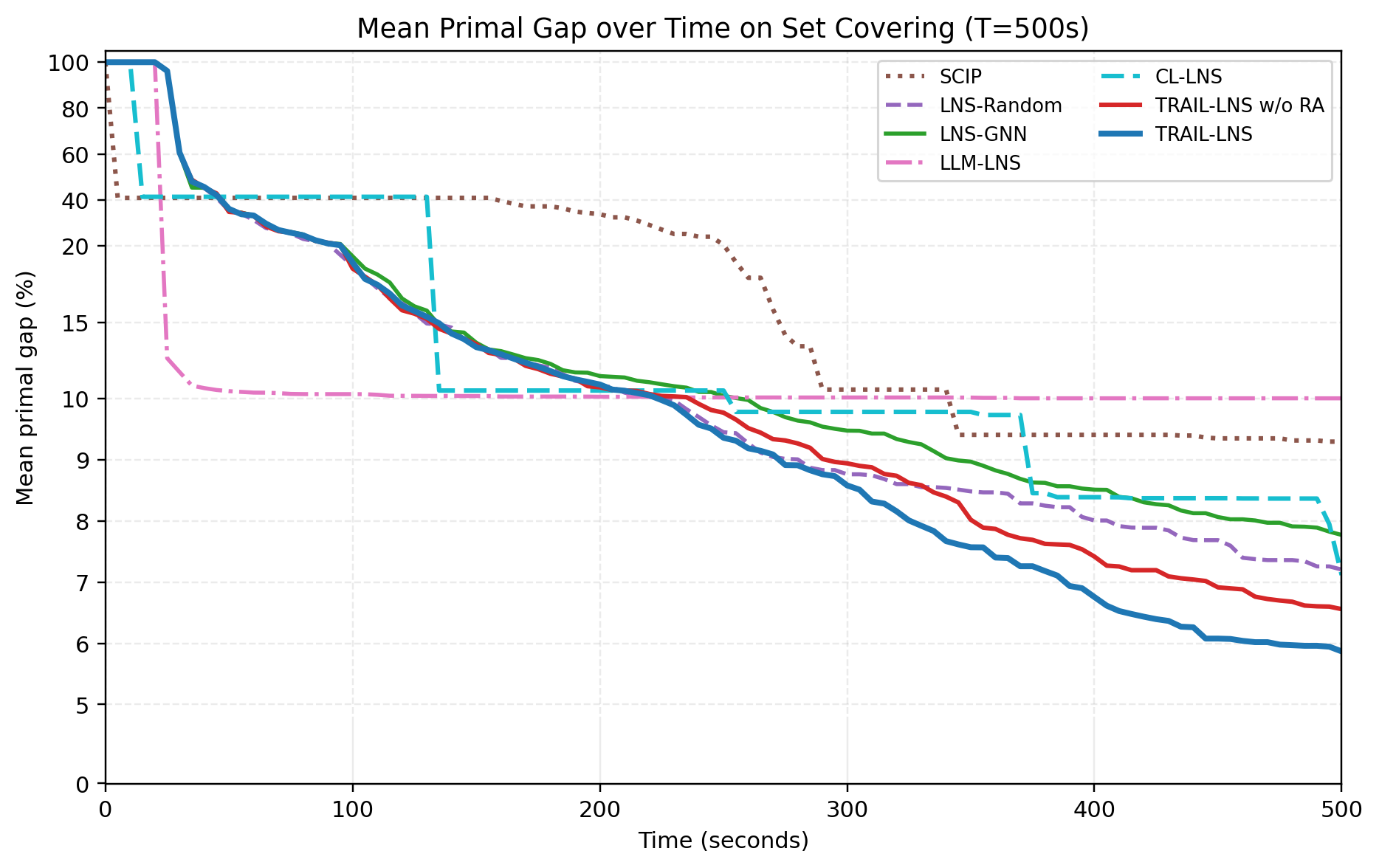}\hfill
    \includegraphics[width=0.33\linewidth]{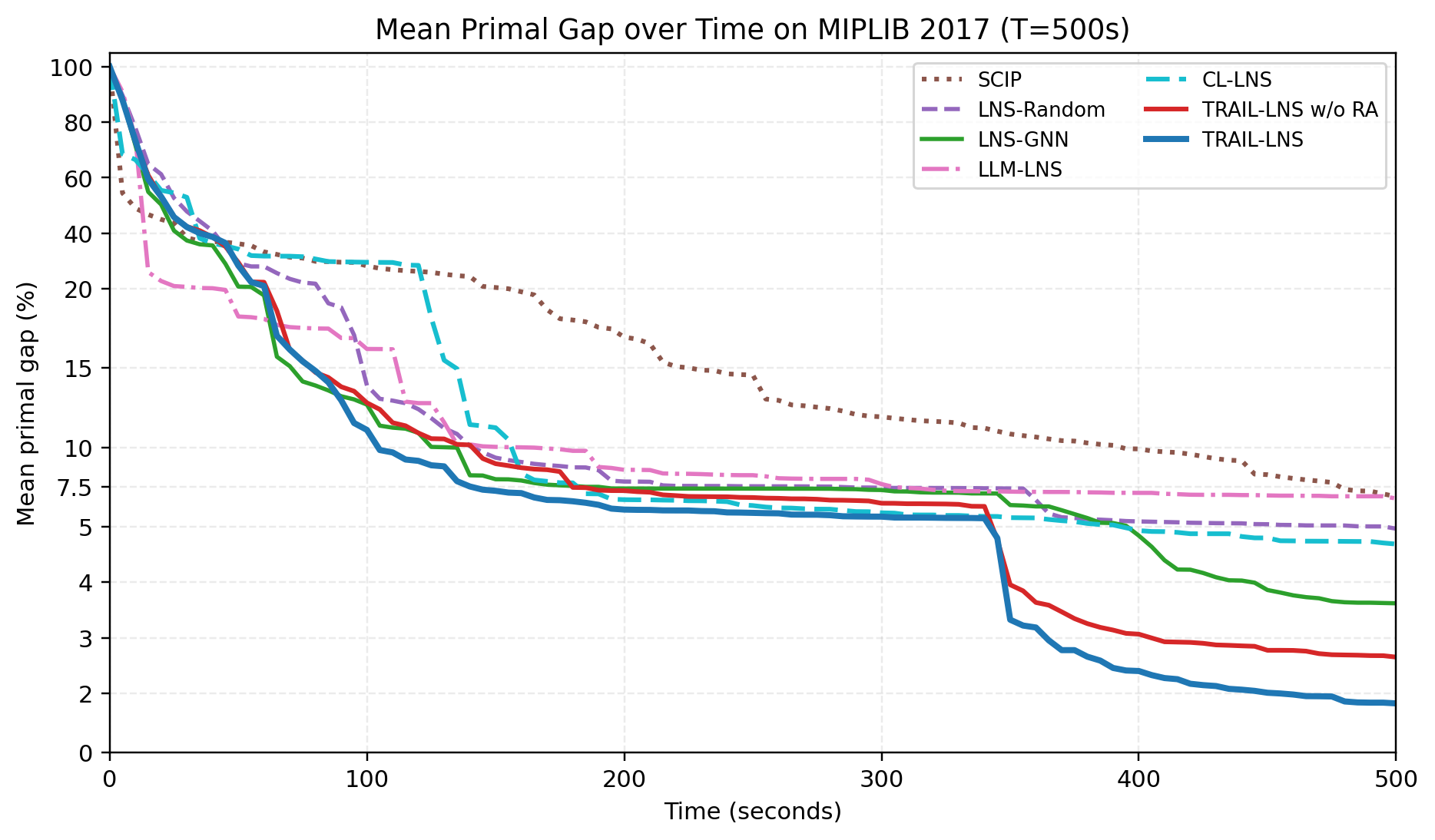}\hfill
    \includegraphics[width=0.33\linewidth]{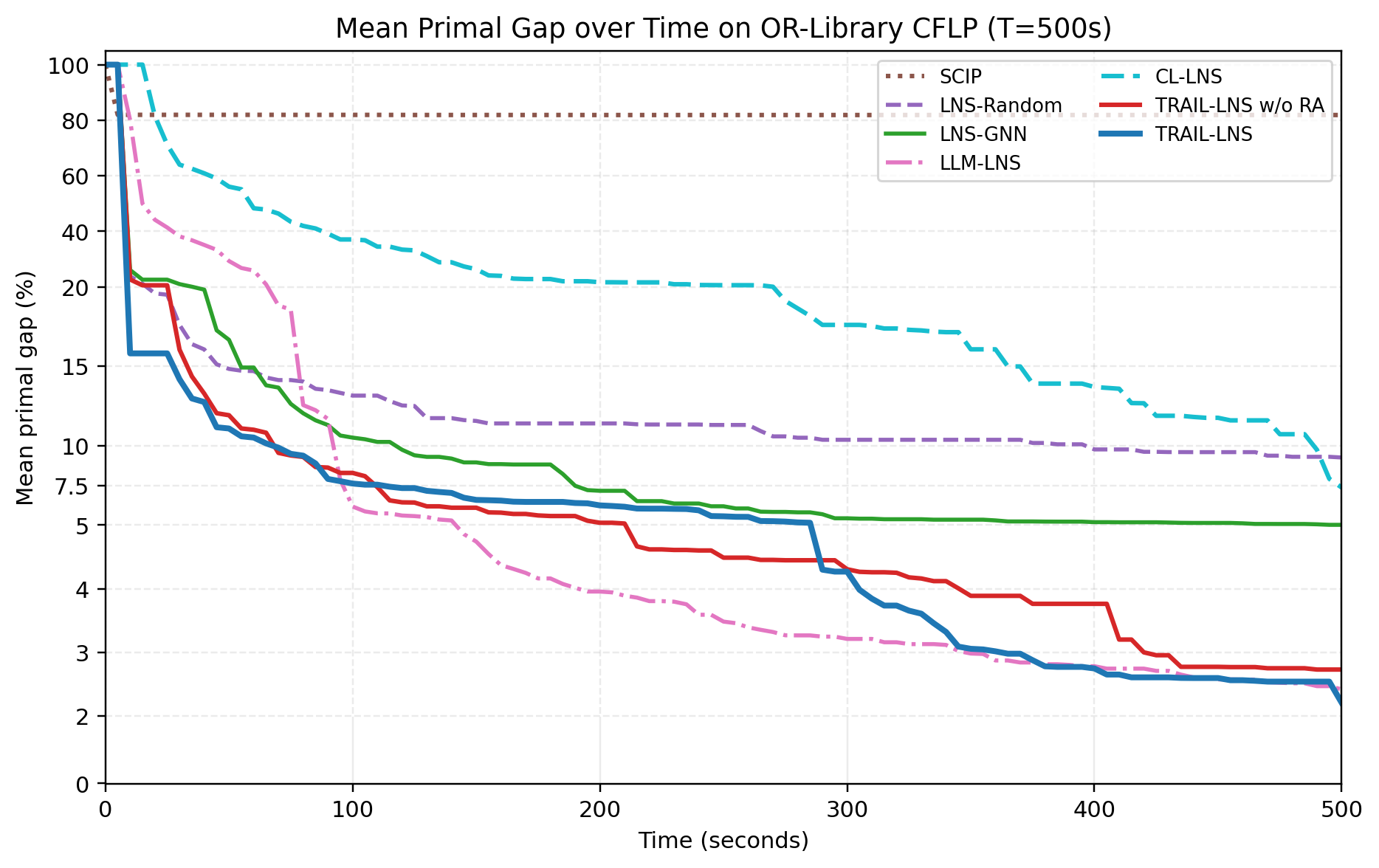}

    \makebox[0.33\linewidth][c]{{\small (a) Set Covering}}\hfill
    \makebox[0.33\linewidth][c]{{\small (b) MIPLIB 2017 }}\hfill
    \makebox[0.33\linewidth][c]{{\small (c) OR-Library CFLP}}
  \caption{Mean primal gap over time on (a) SC, (b) MIPLIB, and (c) CFLP.}
  \label{fig:main_gap_curves}
\end{figure*}

\begin{figure*}[!htbp]
  \centering
    \includegraphics[width=0.33\linewidth]{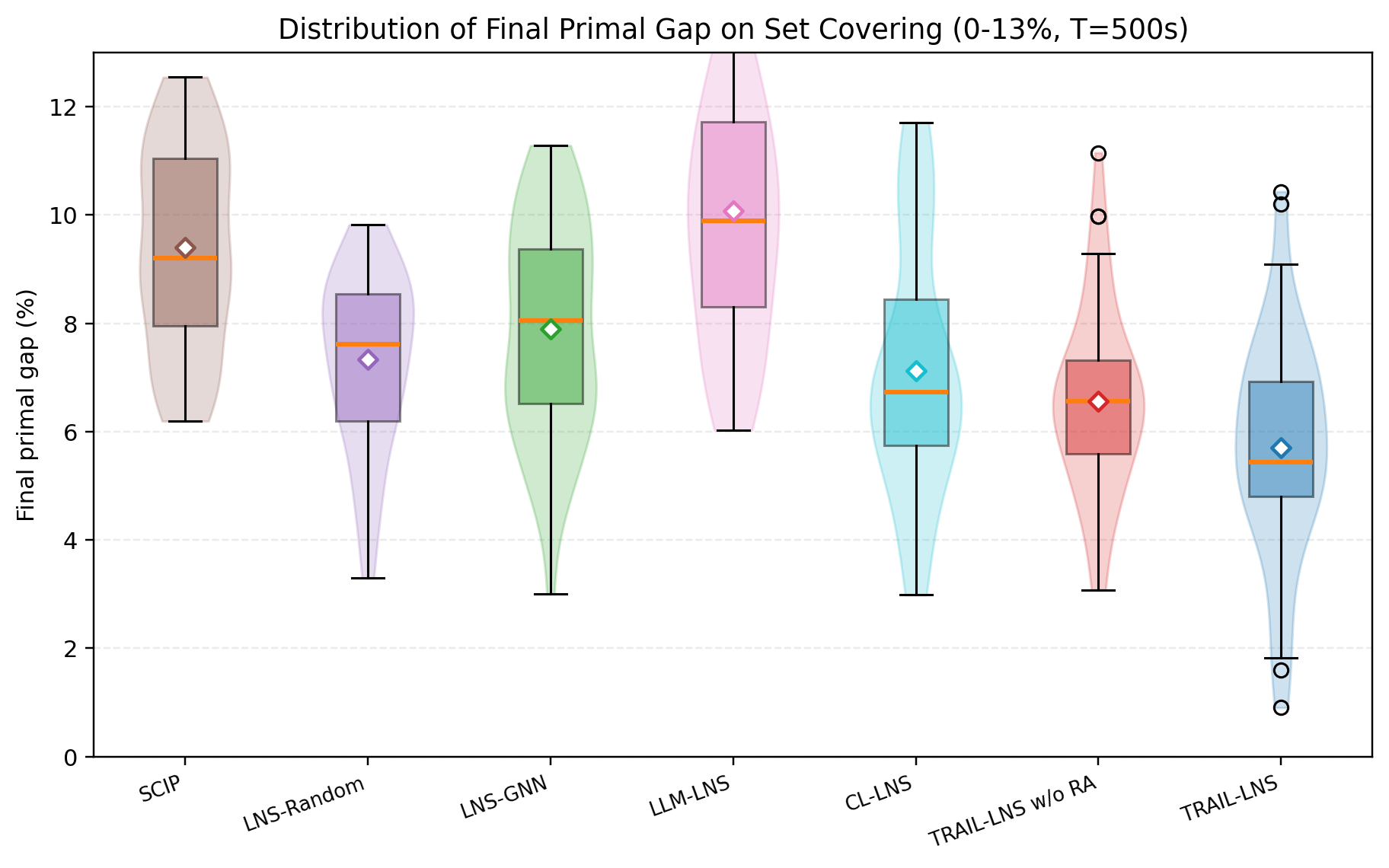}\hfill
    \includegraphics[width=0.33\linewidth]{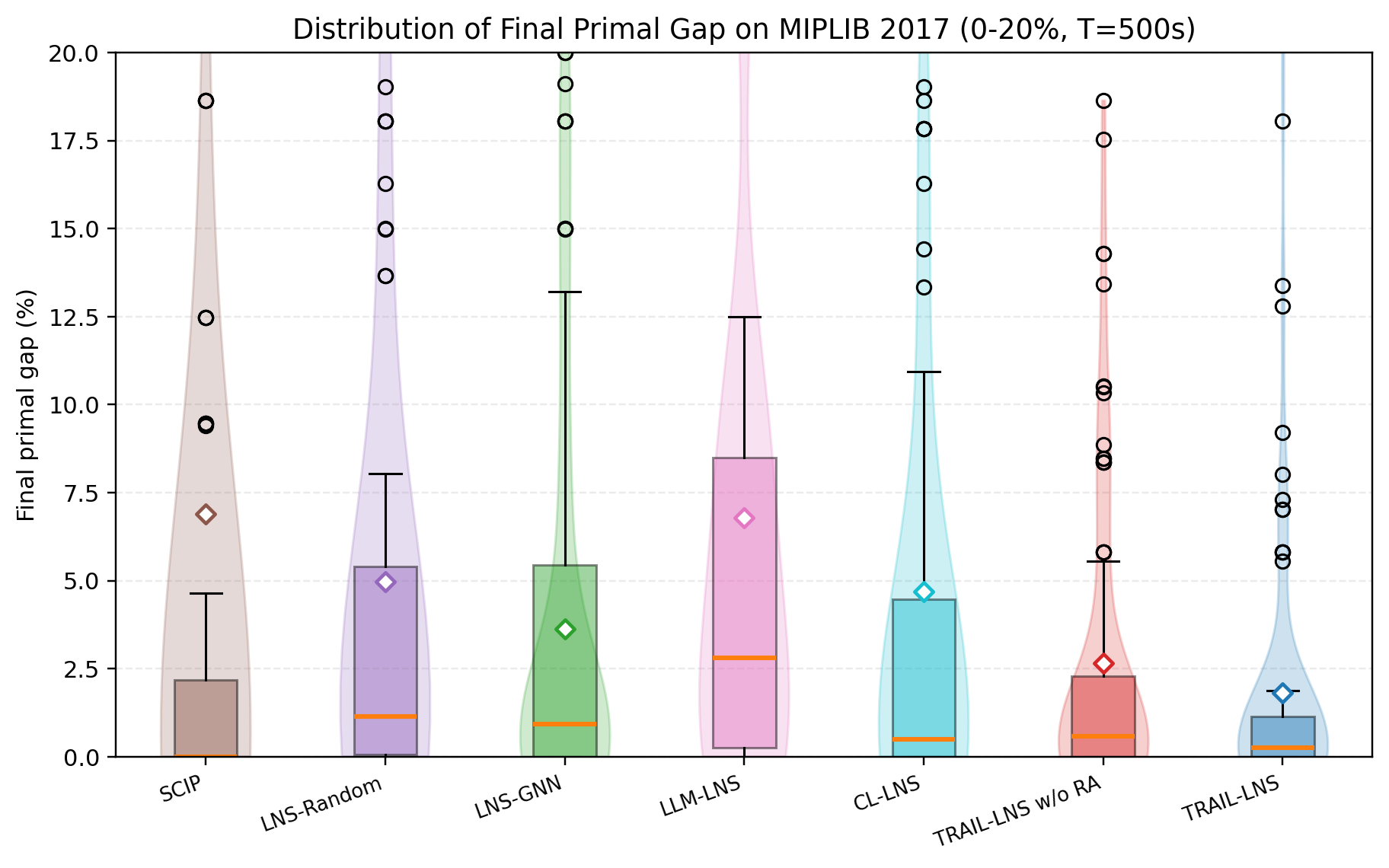}\hfill
    \includegraphics[width=0.33\linewidth]{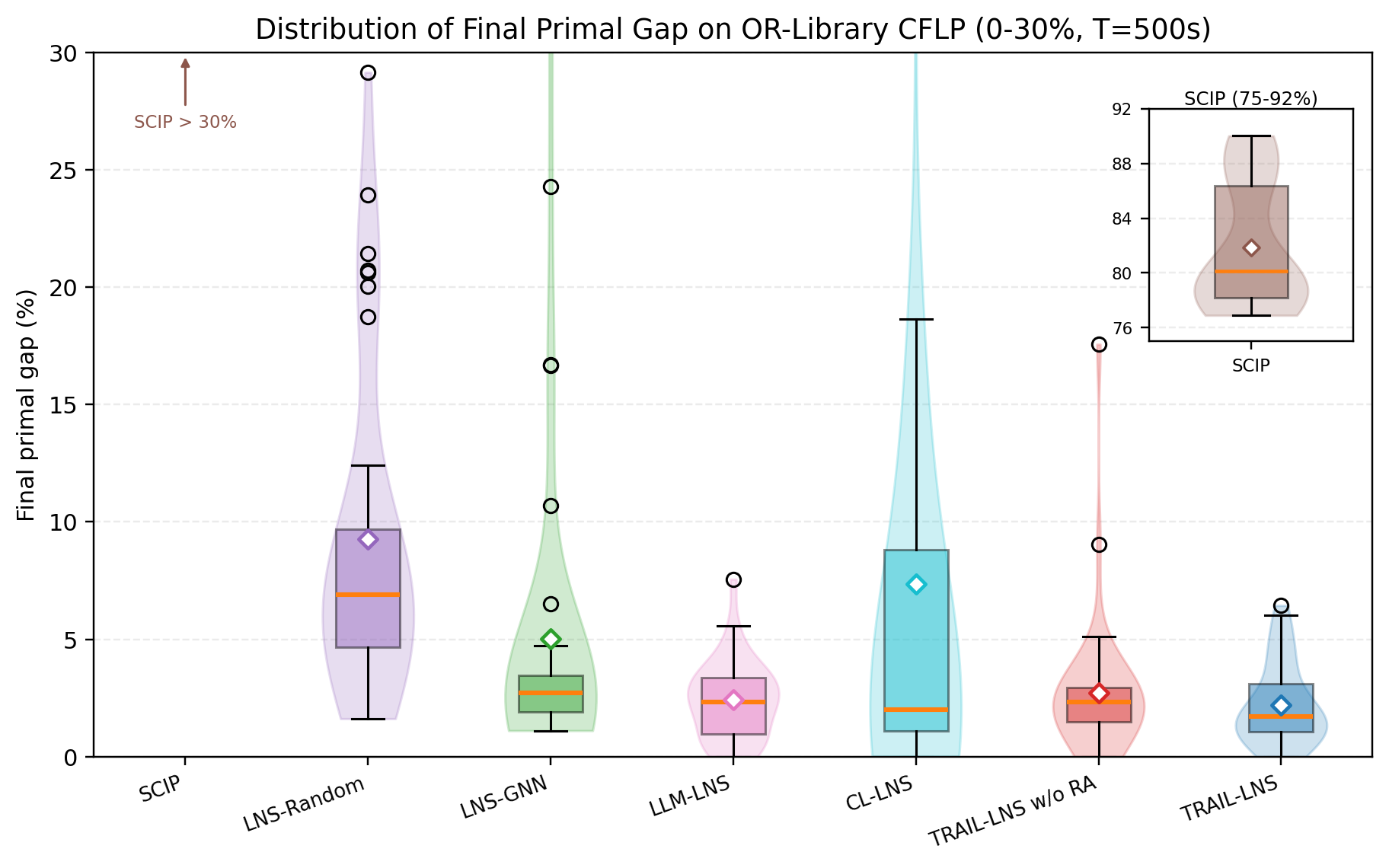}

    \makebox[0.33\linewidth][c]{{\small (a) Set Covering}}\hfill
    \makebox[0.33\linewidth][c]{{\small (b) MIPLIB 2017}}\hfill
    \makebox[0.33\linewidth][c]{{\small (c) OR-Library CFLP}}
  \caption{Distribution of final primal gap across individual test
  instances at $T=500$\,s on (a) SC, (b) MIPLIB, and (c) CFLP.}
  \label{fig:gap_distributions}
\end{figure*}

\paragraph{Finding 2: TRAIL-LNS accelerates primal-gap reduction.}
Figure~\ref{fig:main_gap_curves} shows the mean primal gap over time for methods with full trajectory data.
Early leaders vary across benchmarks, while TRAIL-LNS continues to reduce the primal gap through the full budget.
It becomes the best method at the final time point on SC, MIPLIB, and CFLP.
On SC, the final gap ordering preserves the component hierarchy
TRAIL-LNS $<$ TRAIL-LNS w/o RA $<$ LNS-GNN, and TRAIL-LNS also outperforms CL-LNS and LNS-Random.
Table~\ref{tab:main_ttg} further confirms the time-to-threshold advantage on MIPLIB.
TRAIL-LNS reaches the $1\%$ gap threshold faster than LNS-GNN ($248$\,s vs.\ $302$\,s) and on more instances ($73\%$ vs.\ $51\%$).
At the $0.5\%$ threshold, TRAIL-LNS also improves over LNS-GNN ($278$\,s vs.\ $321$\,s, with $60\%$ vs.\ $43\%$ reach) and over CL-LNS ($322$\,s, $49\%$ reach).
The MIPLIB reach fraction improves monotonically from LNS-GNN to TRAIL-LNS w/o RA and TRAIL-LNS, showing that both proposed components help more instances attain high-quality solutions within the time budget.

% \begin{table}[!htbp]
%  \caption{Mean primal integral at $T=500$\,s (lower is better; best
%  in bold).}
%   \centering
%   \small
%   \setlength{\tabcolsep}{4pt}
%   \begin{tabular}{l c c c}
%     \toprule
%     Method & Set Covering & MIPLIB & OR-Library CFLP \\
%     \midrule
%     SCIP          & 136.04 & 92.66  & 409.64 \\
%     LNS-Random    &  91.53 & 88.59  &  65.40 \\
%     LNS-GNN       &  92.81 & 60.90  &  48.91 \\
%     LLM-LNS       & \textbf{64.50} & 61.67 & 41.19 \\
%     TRAIL-LNS w/o RA       &  78.18 & 55.34  &  33.92 \\
%     TRAIL-LNS   &  67.78 & \textbf{50.66} & \textbf{32.45} \\
%     \bottomrule
%   \end{tabular}
%   \label{tab:main_pi}
% \end{table}

\begin{table}[!htbp]
  \centering
  \small
  \setlength{\tabcolsep}{1pt}
  \begin{tabular}{l c c c c}
    \toprule
    & \multicolumn{2}{c}{MIPLIB 2017} & \multicolumn{2}{c}{OR-Library CFLP} \\
    \cmidrule(lr){2-3}\cmidrule(lr){4-5}
    Method        & $1\%$        & $0.5\%$      & $1\%$        & $0.5\%$ \\
    \midrule
    SCIP          & 297\,s (68\%) & 308\,s (58\%) & 500\,s (0\%)  & 500\,s (0\%) \\
    LNS-Random    & 309\,s (45\%) & 355\,s (35\%) & 500\,s (0\%)  & 500\,s (0\%) \\
    LNS-GNN       & 302\,s (51\%) & 321\,s (43\%) & 500\,s (0\%)  & 500\,s (0\%) \\
    LLM-LNS       & 376\,s (32\%) & 385\,s (30\%) & \textbf{451\,s (25\%)} & 471\,s (14\%) \\
    CL-LNS        & 297\,s (57\%) & 322\,s (49\%) & 484\,s (19\%) & 497\,s (14\%) \\
    \shortstack[l]{TRAIL-LNS\\w/o RA} & \underline{269\,s (60\%)} & \underline{306\,s (48\%)} & \underline{455\,s (18\%)} & \underline{469\,s (8\%)} \\
    TRAIL-LNS    & \textbf{248\,s (73\%)} & \textbf{278\,s (60\%)} & 456\,s (22\%) & \textbf{469\,s (17\%)} \\
    \bottomrule
  \end{tabular}
  \caption{Mean time (s) to reach target primal gaps on MIPLIB and CFLP. Parentheses report the percentage of test instances reaching the target within the $500$\,s budget; lower time and higher percentage are better. Best values are in bold and second-best values are underlined in each column. SC is omitted because no method reaches $\le\!1\%$ gap within the budget.}
  \label{tab:main_ttg}
\end{table}

\paragraph{Finding 3: TRAIL-LNS is robust on heterogeneous and hard instances.}
On the heterogeneous MIPLIB benchmark, TRAIL-LNS achieves the lowest mean final gap ($1.82\%$), outperforming LNS-GNN ($3.62\%$), CL-LNS ($4.69\%$), and TRAIL-LNS w/o RA ($2.65\%$).
It also reaches strict MIPLIB targets faster and on more instances than the neural baselines, including the $0.5\%$ threshold where it reaches the target in $278$\,s on $60\%$ of instances.
On CFLP, CL-LNS does not lead on the strict time-to-threshold metrics.
Within our ablation pair, TRAIL-LNS improves the reach fraction over TRAIL-LNS w/o RA at both $1\%$ ($22\%$ vs.\ $18\%$) and $0.5\%$ ($17\%$ vs.\ $8\%$), suggesting that the RA objective is especially helpful for borderline instances on this benchmark.
Figure~\ref{fig:gap_distributions} further visualizes the final-gap distributions across benchmarks.
In the multi-seed summary of Table~\ref{tab:main_final}, TRAIL-LNS has the lowest mean final gap on SC, MIPLIB, and CFLP.
On MIPLIB and CFLP, it also improves the mean final gap over the topology-only ablation, TRAIL-LNS w/o RA, indicating that RA training improves average performance beyond the topology branch alone.
These results show that TRAIL-LNS achieves lower final gaps and faster primal-gap reduction than the evaluated neural-LNS baselines across heterogeneous and difficult instances.

\paragraph{Mechanistic evidence: pre-repair constraint violations.}
Aggregated over all LNS iterations on MIPLIB, RA training reduces the mean row-normalized violation at the probability-weighted point before repair by $48\%$ and the maximum violation by $74\%$ relative to TRAIL-LNS w/o RA.
Detailed per-benchmark results are provided in Appendix~E.
All accepted incumbents are feasible.
This mechanism complements the end-to-end improvements in primal gap reported above.

\FloatBarrier
\section{Conclusion}
\label{sec:conclusion}

We propose TRAIL-LNS, which addresses two long-standing limitations of neural LNS for MIP through two complementary innovations. To overcome the bounded-hop reach of GNN encoders, the \emph{topology-aware} branch complements local message passing with a learnable persistent-homology encoding that captures global
structural information of the variable--constraint graph, enabling more informed neighborhood selection and higher solution accuracy. To replace the uniform treatment of variable-selection errors during imitation training, the \emph{constraint-sensitive} training mechanism re-weights the loss by a structural tightening score, steering the policy away from mistakes that create hard-to-repair sub-MIPs and thereby improving primal-gap reduction speed and solution quality.

Experiments on synthetic Set Covering, OR-Library CFLP, and the
heterogeneous MIPLIB~2017 benchmarks demonstrate consistent and substantial
gains. 
TRAIL-LNS outperforms the evaluated neural LNS baselines in final solution quality, reducing the mean final primal gap from $3.62\%$ to $1.82\%$ on MIPLIB~2017 and shortening the time to the 1\% gap threshold by 17.9\% compared with LNS-GNN, with the final-quality advantage generalizing across structurally diverse instance families.

\paragraph{Limitations and future work.}
The learned destroy policy and constraint-sensitivity target currently act only on binary variables. Extending the learned components to general-integer variables and mixed discrete--continuous neighborhoods is a natural next step.

\bibliography{aaai2027}

\onecolumn
\appendix

\section{Method Details and Proofs}
\label{app:method}

This appendix provides formal statements for the MIP-conditioned
topological encoding (the MIP-Conditioned Topological Variable Encoding subsection of the main text)
and the repair-aware constraint sensitivity mechanism
(the Repair-Aware Constraint Sensitivity subsection of the main text), together with the LNS
pseudocode and the training-data generation protocol.

\subsection{Validity and Cost of Learnable Graph Filtrations}
\label{app:method-filtration}

\begin{lemma}[Filtration monotonicity]
\label{lem:monotone-app}
For any parameters of the filtration MLPs and any edge
$\{u,v\}\in E$, the pair
$(f_V^{(k)},\,f_E^{(k)})$ defined by
(3)-(5) satisfies the monotonicity
condition~\eqref{eq:filtration-monotone}:
\begin{equation}
f_E^{(k)}\!\big(\{u,v\}\big) \ \ge\ \max\!\Big(f_V^{(k)}(u),\ f_V^{(k)}(v)\Big).
\end{equation}
\end{lemma}
\begin{proof}
$f_E^{(k)}$ in~(5) is the pointwise maximum of
$\tilde f_E^{(k)}$ and the two endpoint values, so the inequality
holds by construction irrespective of the learned weights.
\end{proof}

Lemma~\ref{lem:monotone-app} guarantees that persistent homology on
$(G,f_V^{(k)},f_E^{(k)})$ is well defined, so the triple
$p_v^{(k)}$ is well defined for every choice of weights.

\paragraph{Computational cost.}
Computing all $K_f$ persistence triples for a graph with $K$
nodes and $|E|$ edges costs
$O\!\big(K_f\cdot(|E|\alpha(K)+D\,K)\big)$, where $\alpha$ is the
inverse Ackermann function and $D$ is the GCN hidden dimension;
Union-Find dominates the first term and the filtration MLPs the
second. With $(K_f,D)=(4,64)$ the Union-Find PH pass accounts for $\sim$$80$\,ms within a
$\sim$$0.3$\,s encoder forward pass on a $2000$-row Set Covering
instance and below $0.5\%$ of the MIPLIB budget. The filtrations are learnable and
share per-node features with the GCN backbone (LP value, reduced
cost, coefficient magnitudes), so the PH descriptor adapts to the
supervision signal rather than relying on a fixed hand-crafted
filtration.

\subsection{Expressivity of Topological Variable Encoding}
\label{app:method-expressivity}

\begin{proposition}[Expressivity of topological variable encoding]
\label{prop:expressivity-app}
Let $\mathcal{F}_{\mathrm{GCN}}$ denote the class of per-variable
selection logits realized by the unified-node GCN of
the Unified-Node GCN Encoder subsection of the main text composed with the selection
head~(9), and let $\mathcal{F}_{\mathrm{Topo}}$
denote the same class after appending the topology branch of
the MIP-Conditioned Topological Variable Encoding subsection of the main text. Then
\begin{equation}
\mathcal{F}_{\mathrm{GCN}}\ \subseteq\ \mathcal{F}_{\mathrm{Topo}},
\label{eq:tnn-contains-gcn}
\end{equation}
and the inclusion is strict: the persistence triples
$\{p_v^{(k)}\}$ produced by our learnable vertex--edge filtrations can
distinguish certain non-isomorphic graph pairs that are
indistinguishable by $1$-WL message passing.
\end{proposition}

\begin{proof}
\textbf{(Containment.)}
Set the final-layer weights and bias of $\mathrm{MLP}_{\mathrm{topo}}$
to zero, so that $t_v = 0$ for every $v\in V$ regardless of the
filtration networks. Then $z_v = [h_v;\,0]$, and the columns of
$\mathrm{MLP}_{\mathrm{sel}}$'s first layer that act on the $t_v$
coordinates multiply zero and contribute nothing to the output, so
their values are immaterial. Setting the remaining $h_v$-column
weights and bias of $\mathrm{MLP}_{\mathrm{sel}}$ to those of the
base model's selection head makes the topology-branch logit equal
to the base-model logit at every $v$. Hence every element of
$\mathcal{F}_{\mathrm{GCN}}$ is realised in
$\mathcal{F}_{\mathrm{Topo}}$.

\textbf{(Strict inclusion.)}
The unified-node GCN is a standard message-passing network and is
therefore upper-bounded by the $1$-WL test in distinguishing
power~\cite{xu2019how}; consequently, every function in
$\mathcal{F}_{\mathrm{GCN}}$ assigns identical logits (up to node
permutation) to any pair of $1$-WL-equivalent graphs. In contrast,
persistence descriptors derived from learnable vertex--edge
filtrations coupled by a monotonicity condition such as
(5) are known to separate certain
non-isomorphic graph pairs beyond the reach of
$1$-WL~\cite{horn2021topological,immonen2023rephine}. Take any such
pair $(G_1, G_2)$ and choose filtration parameters that yield
distinct per-node triples $p_v^{(k)}$ on $G_1$ and $G_2$; the
topology-branch logits in $\mathcal{F}_{\mathrm{Topo}}$ then
differ on at least one node, while every logit in
$\mathcal{F}_{\mathrm{GCN}}$ is forced to coincide. This establishes
strict containment.
\end{proof}

\subsection{Repair-Aware Constraint Sensitivity: Boundedness and Stop-Gradient Decoupling}
\label{app:method-cs}

\begin{proof}[Proof of Proposition~1 of the main text]
The other quantities in~(15), namely
$\hat y_i$ and $y_i$, do not depend on $\theta_{\mathrm{cs}}$:
$\hat y_i=\sigma(\mathrm{MLP}_{\mathrm{sel}}(z_i))$ depends only on
$z_i=[h_v;\,t_v]$ and $\theta_{\mathrm{sel}}$, while $y_i$ is a fixed label.
Hence the only dependence of $\mathcal{L}_{\mathrm{sel}}$ on
$\theta_{\mathrm{cs}}$ flows through $w_i=\mathrm{sg}(\hat s_i)$. By
definition of $\mathrm{sg}$, the backward pass treats $w_i$ as a constant
with respect to $\theta_{\mathrm{cs}}$, so
$\nabla_{\theta_{\mathrm{cs}}}\mathcal{L}_{\mathrm{sel}}=0$.

For the bias formula~(17) stated in the main text,
observe that without the stop-gradient the composite loss has the
per-variable derivative
\begin{equation}
\frac{\partial}{\partial \hat s_i}\!\left(\mathcal{L}_{\mathrm{sel}}+\mu\,\mathcal{L}_{\mathrm{cs}}\right)
=\frac{1}{|\mathcal{I}_{\mathrm{bin}}|}\!\left[\mathrm{BCE}(\hat y_i, y_i)
+ 2\mu\,(\hat s_i - s_i^\star)\right],
\label{eq:joint-grad}
\end{equation}
which vanishes precisely at
$\hat s_i^{\,\mathrm{joint}}=s_i^\star-\mathrm{BCE}(\hat y_i, y_i)/(2\mu)$.
The stop-gradient removes the BCE term from the gradient flow into
$\theta_{\mathrm{cs}}$, so the only remaining signal is the regression term
$2\mu(\hat s_i-s_i^\star)$.
\end{proof}

\begin{lemma}[Bounded structural target]
\label{lem:cs-target-app}
For every binary variable $i$, the structural target defined
by~(12) satisfies $s_i^\star\in[1,\,1+\lambda]$.
\end{lemma}
\begin{proof}
By~(11), $\mathrm{tight}_i\ge 0$, and $\epsilon>0$
ensures the denominator in~(12) is strictly positive even
when all $\mathrm{tight}_{i'}=0$. Since
$\mathrm{tight}_i\le\max_{i'}\mathrm{tight}_{i'}\le\max_{i'}\mathrm{tight}_{i'}+\epsilon$,
the ratio
$\mathrm{tight}_i/(\max_{i'}\mathrm{tight}_{i'}+\epsilon)\in[0,1]$, and
therefore $s_i^\star=1+\lambda\cdot\mathrm{tight}_i/(\max_{i'}\mathrm{tight}_{i'}+\epsilon)\in[1,1+\lambda]$.
\end{proof}

\paragraph{Sensitivity-branch cost.}
Computing $s_i^\star$ requires a single sparse matrix-vector product and
costs $O(|E|)$ per sample. The auxiliary MLP adds $16$ hidden units on top
of the existing per-variable embedding; the constraint-head parameter count
is $<\!10\%$ of the base encoder. At inference, Algorithm~\ref{alg:lns} uses
only the selection logit~(9), so the sensitivity branch adds \emph{no}
wall-clock cost to the LNS loop. The $48\%$ mean and $74\%$ maximum reduction
in pre-repair row-normalized violations are reported in
Appendix~\ref{app:ablation}.

\subsection{Training Data Generation and Inference Algorithm}
\label{app:method-train}

\paragraph{Training data.}
Following Sonnerat et al.~\cite{sonnerat2021lns}, we generate
imitation samples by letting SCIP solve each training instance
with \texttt{limits/solutions} set to $K_{\mathrm{sol}}$
($K_{\mathrm{sol}}=21$ on MIPLIB and $K_{\mathrm{sol}}=15$ on SC)
and recording every improving incumbent
$\hat x^{(1)},\ldots,\hat x^{(K_{\mathrm{sol}})}$. 
For every pair of consecutive incumbents we extract the imitation label
\[
y_i^{(t)}
=
\mathbf{1}\!\left[\hat{x}_i^{(t+1)}\neq \hat{x}_i^{(t)}\right],
\qquad i\in\mathcal I_{\mathrm{bin}},
\]
so that \(y_i^{(t)}=1\) iff binary variable \(i\) flips between two consecutive improving solutions.
The per-sample flip ratio is
\[
\rho^{(t)}
=
\frac{1}{|\mathcal I_{\mathrm{bin}}|}
\sum_{i\in\mathcal I_{\mathrm{bin}}} y_i^{(t)} .
\] 
We discard samples with $\rho^{(t)} > 0.25$, because large flips
arise predominantly from the initial-heuristic jump and are not
representative of LNS-scale neighborhood moves. For the repair-aware sensitivity branch
we additionally record the target $s_i^\star$ defined
in~(12). After filtering, training MIPLIB uses
$1173$ samples; Set Covering uses $1365$.

\paragraph{Optimizer.}
The combined objective~(16) is minimised with
Adam~\cite{kingma2015adam} under exponential learning-rate decay,
gradient clipping, and early stopping on validation AUC, with the sensitivity range $\lambda$ from Eq.~(12) and the loss weight $\mu$ from Eq.~(16) kept fixed across experiments.

\paragraph{Inference loop.}
Algorithm~1 formalises the destroy--repair loop. The destroy ratio
follows the schedule
\begin{equation}
r_{t+1} =
\begin{cases}
r_0, & \text{if iteration $t$ improved the incumbent},\\
\min\big(\alpha_r\, r_t,\ 1\big), & \text{otherwise},
\end{cases}
\label{eq:destroy-rule}
\end{equation}
and the unfixed set is drawn by repeated competition
\begin{equation}
\Pr\big[i\in U_t\mid i\notin U_t^{<s}\big] \propto (\hat y_i+\epsilon)^{1/\tau},
\label{eq:competitive-sample}
\end{equation}
with $\tau=2.0$, $r_0=0.25$, $\alpha_r=2.0$, $\epsilon=10^{-3}$.

\begin{algorithm}[!htbp]
\caption{TRAIL-LNS inference on a single MIP instance.}
\label{alg:lns}
\begin{algorithmic}[1]
  \REQUIRE MIP $(c, A, b, l, u, \mathcal{I}_{\mathrm{bin}})$; trained encoder $\phi$;
           time budget $T$; sub-MIP budget $T_s$; initial ratio $r_0$;
           ratio factor $\alpha_r$; temperature $\tau$.
  \STATE Run SCIP with root-node budget $T_{\mathrm{init}}$ to obtain an
         initial incumbent $\hat x$, and build the static variable/constraint/edge
         features of Table~\ref{tab:features}.
  \STATE $t \leftarrow 0$,\quad $r_t \leftarrow r_0$.
  \WHILE{elapsed time $<T$}
    \STATE Run $\phi$ on the bipartite graph and compute per-variable
           logits $\{\hat y_i\}_{i\in\mathcal{I}_{\mathrm{bin}}}$ via~(9).
    \STATE Sample unfixed set $U_t$ of size
           $M_t=\lceil r_t|\mathcal{I}_{\mathrm{bin}}|\rceil$ by the repeated-competition
           rule~\eqref{eq:competitive-sample}.
    \STATE Fix \(x_i \leftarrow \hat{x}_i\) for \(i\in\mathcal I_{\mathrm{bin}}\setminus U_t\), while all other variables remain free, and solve the resulting sub-MIP with SCIP under budget \(T_s\); let \(\hat{x}'\) be the returned solution.
    \IF{$c^\top \hat x' < c^\top \hat x$}
       \STATE $\hat x \leftarrow \hat x'$,\quad $r_{t+1}\leftarrow r_0$.
    \ELSE
       \STATE $r_{t+1}\leftarrow \min(\alpha_r\,r_t, 1)$.
    \ENDIF
    \STATE $t\leftarrow t+1$.
  \ENDWHILE
  \RETURN $\hat x$.
\end{algorithmic}
\end{algorithm}

\section{Implementation details}
\label{app:impl}

\subsection{Bipartite graph and unified-node features}
\label{app:impl-features}

The unified $34$-dimensional input vector of node $k$ in the
unified-node GCN of the Unified-Node GCN Encoder subsection of the main text is
\begin{equation}
    x_k =
\begin{cases}
[x^{(\mathrm{var})}_k; 0_7; 1] \in \mathbb{R}^{34}, 
& 1 \le k \le n \quad \text{(variable)},\\
[0_{28}; r_{k-n}; 0] \in \mathbb{R}^{34}, 
& n < k \le n+m \quad \text{(constraint)}.
\end{cases}
\label{eq:node-features}
\end{equation}
where the last entry is a type indicator (variable = 1, constraint = 0). 
The vector \(x_i^{(\mathrm{var})}\in\mathbb{R}^{26}\) contains all variable-side features listed in Table~\ref{tab:features}, including objective coefficients, bounds, type indicators, LP-relaxation features, and incumbent-history features. 
It is padded with seven zeros on the constraint-feature side to form the unified 34-dimensional node vector.
Edges carry the coefficient $A_{ji}$ as their only
feature, used as the entry of a symmetric sparse adjacency
$\mathbf{A}\in\mathbb{R}^{K\times K}$ with
$\mathbf{A}_{i,\,n+j}=\mathbf{A}_{n+j,\,i}=A_{ji}$.

\begin{table}[!htbp]
 \caption{
 Variable, constraint, and edge features on the MIP bipartite graph. Variable features have dimension 26, constraint features have dimension 5, and edge features have dimension 1. The 26-dimensional variable feature already includes objective coefficients, bounds, type indicators, LP-relaxation features, and incumbent-history features. Variable nodes use \([x_i^{(\mathrm{var})};0_7;1]\), while constraint nodes use \([0_{28};r_j;0]\), yielding the common 34-dimensional feature vector used by the unified-node GCN encoder.
 }
  \centering
  \small
  \setlength{\extrarowheight}{2pt}
  \begin{tabularx}{\linewidth}{@{}l >{\raggedright\arraybackslash}X@{}}
    \toprule
    \textbf{Side (dim)} & \textbf{Features} \\
    \midrule
    Variable ($26$) &
    \textit{Objective \& bounds:} objective coefficient (duplicated, $2$ dims);
    lower / upper bounds; has-lower-bound / has-upper-bound flags.\newline
    \textit{Type:} one-hot variable type (binary $=1$, integer $=0.5$,
    continuous $=0$); binary-indicator duplicate; is-integer mask.\newline
    \textit{LP relaxation:} LP value; one-hot reduced-cost sign;
    LP fractionality $\min(\mathrm{frac},1-\mathrm{frac})$.\newline
    \textit{Incumbent history:} current incumbent value; three
    past-incumbent slots, each contributing a value and a
    was-available flag ($2\times 3 = 6$ dims).
    \\
    \addlinespace[2pt]
    \midrule
    \addlinespace[2pt]
    Constraint ($5$) &
    \textit{Type \& bounds:} type indicator; right-hand side (lower
    bound for $\ge$ rows, upper bound for $\le$ rows);
    has-lower-bound / has-upper-bound flags.\newline
    \textit{Structure:} row degree (number of incident variables).
    \\
    \addlinespace[2pt]
    \midrule
    \addlinespace[2pt]
    Edge ($1$) &
    Constraint coefficient $A_{ji}$.
    \\
    \bottomrule
  \end{tabularx}
  \label{tab:features}
\end{table}

\subsection{Persistent homology on a graph: full formalism}
\label{app:impl-ph}

Given a vertex-filtration $f_V : V \to \mathbb{R}$ and an
edge-filtration $f_E : E \to \mathbb{R}$ satisfying the
monotonicity condition
\begin{equation}
f_E(\{u,v\}) \geq \max\big(f_V(u),\ f_V(v)\big)\quad \forall\, \{u,v\}\in E,
\label{eq:filtration-monotone}
\end{equation}
one builds a nested sequence of subgraphs
\begin{equation}
G_t = \big(\{v\in V: f_V(v)\le t\},\ \{e\in E: f_E(e)\le t\}\big),
\qquad t_1 < t_2 \Rightarrow G_{t_1}\subseteq G_{t_2},
\label{eq:filtration-nested}
\end{equation}
and records, for each connected component and each independent
cycle, the filtration level at which it appears (\emph{birth}) and
the level at which it merges into another component or is filled
(\emph{death}). The multiset of $(\text{birth},\text{death})$
pairs in dimension $d$ is the $d$-dimensional persistence diagram
$\mathrm{Dgm}_d(G,f)$. In dimension $0$ components are born when a
vertex is added to $G_t$ and die when two components merge through
a newly added edge (the elder
rule~\cite{edelsbrunner2002persistence}); in dimension $1$, cycles
are born when a cycle-closing edge is added and, in our graph
setting, are assigned death value $+\infty$ because an unfilled
graph has no $2$-cells. For numerical use we truncate infinite
death values to a fixed large constant. Both
dimensions can be computed in time $O(|E|\alpha(|V|))$ by the
Union-Find algorithm, where $\alpha$ is the inverse Ackermann
function.

\subsection{Compute setup}
\label{app:impl-hyperparams}

All experiments run on a single NVIDIA RTX~4090 GPU for the
neural encoder and on up to $96$ CPU threads for SCIP, with the
persistent-homology computation handled by a single-thread
C\texttt{++} Union-Find implementation. The learning pipeline is
written in PyTorch~\cite{paszke2019pytorch} on top of PyTorch
Geometric~\cite{fey2019pyg}, and SCIP is invoked through
PySCIPOpt~\cite{maher2016pyscipopt}. The standalone SCIP baseline uses default settings with a $500$~s time limit per instance. For LNS initialization, SCIP searches only the root node (\texttt{limits/nodes} $=1$) for $5$--$10$~s. Both the preprocessing budget and the per-step sub-MIP budget are
kept small relative to the $500$-second inference budget so that
selector quality, rather than solver time per step, drives the
comparison.

\subsection{Hyperparameters and Training Details}
\label{app:impl-hyperparam-table}

Table~\ref{tab:hyperparams} summarizes the hyperparameters and implementation settings used in all experiments.

\begin{table}[!htbp]
 \caption{Complete hyperparameters and training details for
 TRAIL-LNS.}
 \centering
 \small
 \setlength{\tabcolsep}{3.5pt}
 \begin{tabular}{@{}l l c@{}}
   \toprule
   \textbf{Category} & \textbf{Hyperparameter} & \textbf{Value} \\
   \midrule
   \multirow{5}{*}{GCN Encoder}
     & Hidden dimension $D$                & $64$ \\
     & Message-passing rounds $L$          & $5$ \\
     & GCN MLP hidden size                 & $64$ \\
     & Unified node feature dimension      & $34$ \\
   \cmidrule{2-3}
     & Past incumbent slots $N_{\mathrm{past}}$ & $3$ \\
   \midrule
   \multirow{5}{*}{Topology Branch}
     & Number of learnable filtrations $K_f$   & $4$ \\
     & Topological embedding dimension $D_{\mathrm{topo}}$ &
        $64$ \\
     & $\mathrm{MLP}_{\mathrm{topo}}$ hidden size &
        $64$ \\
     & Filtration MLP architecture ($\mathrm{MLP}_V^{(k)},\mathrm{MLP}_E^{(k)}$) &
        $64 \rightarrow 16 \rightarrow 4$ \\
   \cmidrule{2-3}
     & PH computation                   &  C++ Union--Find implementation \\
   \midrule
   \multirow{4}{*}{Constraint Sensitivity}
     & Sensitivity range $\lambda$      & $1.0$ \\
     & Sensitivity-loss weight $\mu$             & $0.5$ \\
     & Sensitivity-target normalisation $\epsilon$ (Eq.~12) &
        $10^{-8}$ \\
     & $\mathrm{MLP}_{\mathrm{cs}}$ hidden units & $16$ \\
   \midrule
   \multirow{2}{*}{Selection Head}
     & $\mathrm{MLP}_{\mathrm{sel}}$ hidden size &
        $32$ \\
     & Output activation                & Sigmoid \\
   \midrule
   \multirow{5}{*}{Destroy--Repair Loop}
     & Sampling temperature $\tau$          & $2.0$ \\
     & Initial destroy ratio $r_0$          & $0.25$ \\
     & Destroy ratio growth factor $\alpha_r$ & $2.0$ \\
     & Competitive sampling $\epsilon$ (Eq.~\ref{eq:competitive-sample}) &
        $10^{-3}$ \\
     & Inference time budget $T$            & $500$\,s \\
   \midrule
   \multirow{4}{*}{Training Data}
     & Max incumbents $K_{\mathrm{sol}}$ (MIPLIB) & $21$ \\
     & Max incumbents $K_{\mathrm{sol}}$ (SC)     & $15$ \\
     & Training samples (MIPLIB, after filter) & $1173$ \\
     & Training samples (SC, after filter)      & $1365$ \\
   \midrule
   \multirow{2}{*}{Solver Budget}
     & Initial root-node budget $T_{\mathrm{init}}$ &
        $5$--$10$\,s \\
     & Sub-MIP per-step budget $T_s$ &
        $30$\,s on MIPLIB, $15$\,s otherwise \\
   \midrule
   \multirow{5}{*}{Optimisation}
     & Optimizer                        & Adam~\cite{kingma2015adam} \\
     & Learning rate                    & $10^{-3}$ \\
     & Batch size                       & $1$ \\
     & Gradient clipping max norm       & $1.0$ \\
     & LR schedule                      & Exponential decay \\
   \midrule
   Reproducibility
     & Hardware                         & 1$\times$NVIDIA RTX~4090, $\le 96$ CPU threads \\
   \bottomrule
 \end{tabular}
 \label{tab:hyperparams}
\end{table}

\FloatBarrier

\section{Benchmark Details}
\label{app:benchmarks}

This appendix provides the full dataset descriptions and splits referenced
in the Experimental Setup subsection of the main text. 

\paragraph{Set Covering (SC).}
A synthetic, homogeneous benchmark comprising $150$ Balas-Ho set
covering instances~\cite{balas2009set} ($2000$~rows $\times$
$1000$~columns, density $0.05$), partitioned $70/10/20$ into train,
validation, and test sets. Because every instance shares an identical
generator and constraint structure, SC isolates each design component's
contribution from instance-level variation, serving as the cleanest
testbed for measuring the additive benefit of the topology and
repair-aware constraint-sensitivity branches.

\paragraph{OR-Library CFLP.}
A structurally homogeneous but more complex benchmark drawn from the
OR-Library \texttt{capa}-\texttt{capc} Large set~\cite{beasley1990orlib}
($100$~facilities $\times$ $1000$~customers), partitioned $70/10/20$.
Every instance combines bipartite assignment and capacity-knapsack
constraints, forming a constraint system distinct from both pure set
covering and general MIPs. CFLP tests whether gains observed on SC
transfer to a different, harder problem class.

\paragraph{MIPLIB~2017.}
A heterogeneous benchmark drawn from MIPLIB~2017~\cite{gleixner2021miplib2017},
spanning scheduling, network design, set covering, facility location, and
combinatorial auctions. After excluding instances marked as infeasible or
with open status in the official metadata, and those that SCIP solves to
optimality within a short root-node budget (which carry no informative
primal-gap signal), the remainder is partitioned $70/10/20$. We do not restrict MIPLIB to pure-binary instances; on mixed instances, TRAIL-LNS learns and samples destroy decisions only for binary variables, while all variables remain in the graph and the resulting sub-MIP is repaired by SCIP. MIPLIB tests
whether performance gains observed on homogeneous benchmarks survive the
structural diversity of real-world MIPs. For example, the (variables, constraints, binaries) counts are $(65{,}832,100,65{,}832)$ for eilA101-2, $(63{,}019,509,63{,}009)$ for rail507, $(63{,}009,507,63{,}009)$ for fast0507, $(5{,}174,42{,}680,2{,}349)$ for momentum1, and $(14{,}544,29{,}452,288)$ for neos-5188808-nattai.

\section{Per-dataset detailed results}
\label{app:results}

This appendix gives the full metric breakdowns for each
benchmark; the merged headline table appears in
the Main Results subsection of the main text. It also includes a scale-transfer study in
which SC-trained policies are evaluated on larger Set Covering
instances without retraining.

We use two component ablations in the large-scale study. \textbf{TRAIL-LNS w/o Topo} removes the topological branch while retaining repair-aware constraint-sensitivity training, whereas \textbf{TRAIL-LNS w/o RA} retains the topological branch but removes the repair-aware constraint-sensitivity objective. Here, RA denotes repair-aware supervision rather than the SCIP repair operator; all variants use the same SCIP-based sub-MIP repair procedure.

\subsection{Set Covering}
\label{app:results-sc}

This subsection reports the primal metrics on the Set Covering test cohort under $T = 500$~s. Table~\ref{tab:sc_gap_at_t} traces the mean primal gap at fixed time points and Table~\ref{tab:sc_final} gives the multi-seed final primal-gap summary. SC is the most homogeneous of our three benchmarks, so the final-gap ordering TRAIL-LNS $<$ TRAIL-LNS w/o RA $<$ LNS-GNN isolates the additive contribution of the topology and RA components from instance-level variation.

\begin{table}[!htbp]
 \caption{Set Covering: mean primal gap at $t$ (lower is better;
 best in bold). LLM-LNS reduces the gap fastest in the early
 phase, but TRAIL-LNS keeps improving thereafter while LLM-LNS plateaus.}
  \centering
  \small
  \begin{tabular}{l c c c c c c c}
    \toprule
    Time & SCIP & LNS-Random & LNS-GNN & LLM-LNS & CL-LNS & TRAIL-LNS w/o RA & TRAIL-LNS \\
    \midrule
     30\,s & 40.86\% & 61.55\% & 60.27\% & \textbf{11.74\%} & 41.33\% & 60.35\% & 60.63\% \\
     60\,s & 40.86\% & 31.19\% & 33.17\% & \textbf{10.40\%} & 41.33\% & 32.95\% & 33.17\% \\
     90\,s & 40.86\% & 20.93\% & 21.22\% & \textbf{10.30\%} & 41.33\% & 21.31\% & 20.98\% \\
    120\,s & 40.86\% & 16.28\% & 16.55\% & \textbf{10.18\%} & 41.33\% & 15.78\% & 16.09\% \\
    300\,s & 10.59\% &  8.76\% &  9.48\% & 10.08\% &  9.78\% &  8.94\% & \textbf{ 8.58\%} \\
    500\,s &  9.30\% &  7.21\% &  7.77\% & 10.02\% &  7.12\% &  6.56\% & \textbf{ 5.87\%} \\
    \bottomrule
  \end{tabular}
  \label{tab:sc_gap_at_t}
\end{table}

Table~\ref{tab:sc_gap_at_t} reveals a clear primal-gap reduction hierarchy. 
At $t=30$\,s, LLM-LNS has the smallest mean gap ($11.74\%$), while SCIP and CL-LNS remain near $41\%$ and the other LNS variants are around $60\%$.
LLM-LNS keeps the early lead through $120$\,s, consistent with its ability to exploit the homogeneous structure of Set Covering instances.
However, it plateaus at around $10\%$, whereas TRAIL-LNS continues to improve and reaches $5.87\%$ at $500$\,s, yielding a $1.7\times$ lower mean gap than LLM-LNS. 
At the final time point, the gap ordering TRAIL-LNS $<$ TRAIL-LNS w/o RA $<$ LNS-GNN shows that the topology and RA components provide additive improvements to the primal-gap reduction trajectory.

\begin{table}[!htbp]
 \caption{Set Covering: final primal gap at $T=500$\,s, reported with distribution statistics over multiple random seeds. TRAIL-LNS attains the lowest mean among all seven methods.}
  \centering
  \small
  \setlength{\tabcolsep}{4pt}
  \begin{tabular}{l c c c c}
    \toprule
    Method & Mean & Median  & Min & Max \\
    \midrule
    SCIP & 9.30\% & 9.21\%  & 6.19\% & 12.54\% \\
    LNS-Random & 7.21\% & 7.62\%  & 3.30\% & 9.82\% \\
    LNS-GNN & 7.77\% & 8.05\%  & 3.01\% & 11.28\% \\
    LLM-LNS & 10.02\% & 9.89\%  & 6.03\% & 15.59\% \\
    CL-LNS & 7.12\% & 6.73\%  & 2.98\% & 11.71\% \\
    TRAIL-LNS w/o RA & \underline{6.56\%} & 6.56\%  & 3.08\% & 11.15\% \\
    TRAIL-LNS & \textbf{5.87\%} & 5.44\%  & 0.90\% & 10.43\% \\
    \bottomrule
  \end{tabular}
  \label{tab:sc_final}
\end{table}

Table~\ref{tab:sc_final} summarizes the final primal-gap distribution on Set Covering at $T=500$~s. TRAIL-LNS attains the lowest reported mean ($5.87\%$) and median ($5.44\%$), improving on TRAIL-LNS w/o RA ($6.56\%$ for both statistics). The table therefore supports an advantage in central tendency for TRAIL-LNS, but not a claim of uniformly lower run-to-run dispersion.

\subsection{Large-scale transfer from the SC training distribution}
\label{app:results-sc-large}

The standard SC experiment above evaluates models on the same
$2000\times1000$ generator used for training. To test whether the learned
destroy policies capture scale-stable structure rather than only fitting
the training size, we additionally evaluate the SC-trained models
zero-shot on four larger Set Covering families: $4000\times2000$,
$8000\times2500$, $12000\times3000$, and $16000\times3500$. No learned
model is retrained or fine-tuned for these larger instances. The solver
budget is increased to $T=1200$\,s so the larger instances have time for
several repair iterations. In addition to SCIP,
LNS-Random, and LNS-GNN, this transfer experiment includes both component
ablations, \textbf{TRAIL-LNS w/o Topo} and \textbf{TRAIL-LNS w/o RA},
defined above.

\begin{table}[!htbp]
 \caption{Large-scale Set Covering transfer: average final primal gap
 (\%) at $T=1200$\,s on larger SC instances. All learned models were
 trained on the original $2000\times1000$ SC instances and evaluated
 zero-shot on larger sizes (lower is better). Best values are in bold
 and second-best values are underlined in each column.}
  \centering
  \small
  \setlength{\tabcolsep}{4pt}
  \begin{tabular}{l c c c c}
    \toprule
    Method & $4000\times2000$ & $8000\times2500$ & $12000\times3000$ & $16000\times3500$ \\
    \midrule
    SCIP        &  9.278\% & 9.372\% &  9.435\% & 25.164\% \\
    LNS-Random  &  8.245\% & 8.709\% & 10.640\% & 11.192\% \\
    LNS-GNN     &  7.554\% & 7.397\% &  9.266\% & 11.620\% \\
    TRAIL-LNS w/o Topo      &  6.941\% & 6.683\% &  8.633\% & 10.433\% \\
    TRAIL-LNS w/o RA    & \underline{6.515\%} & \underline{6.318\%} & \underline{8.056\%} & \underline{10.229\%} \\
    TRAIL-LNS  & \textbf{6.046\%} & \textbf{6.217\%} & \textbf{7.536\%} & \textbf{9.807\%} \\
    \bottomrule
  \end{tabular}
  \label{tab:sc_large_scale_final}
\end{table}

Table~\ref{tab:sc_large_scale_final} shows that TRAIL-LNS remains the
best method at every larger scale. The advantage is not confined to the
smallest transfer setting: TRAIL-LNS improves over LNS-GNN from
$7.554\%$ to $6.046\%$ on $4000\times2000$, from $7.397\%$ to $6.217\%$
on $8000\times2500$, from $9.266\%$ to $7.536\%$ on
$12000\times3000$, and from $11.620\%$ to $9.807\%$ on
$16000\times3500$. On the largest instances, SCIP degrades sharply to
$25.164\%$, while all LNS variants remain near the $10$--$12\%$ range;
the full TRAIL-LNS model attains the lowest mean gap at $9.807\%$.
This suggests that the learned neighborhood policy transfers beyond the
training scale within the same SC problem family, with the strongest
results obtained when topology and constraint sensitivity are combined.

\begin{figure}[!ht]
  \centering
  \includegraphics[width=0.74\linewidth]{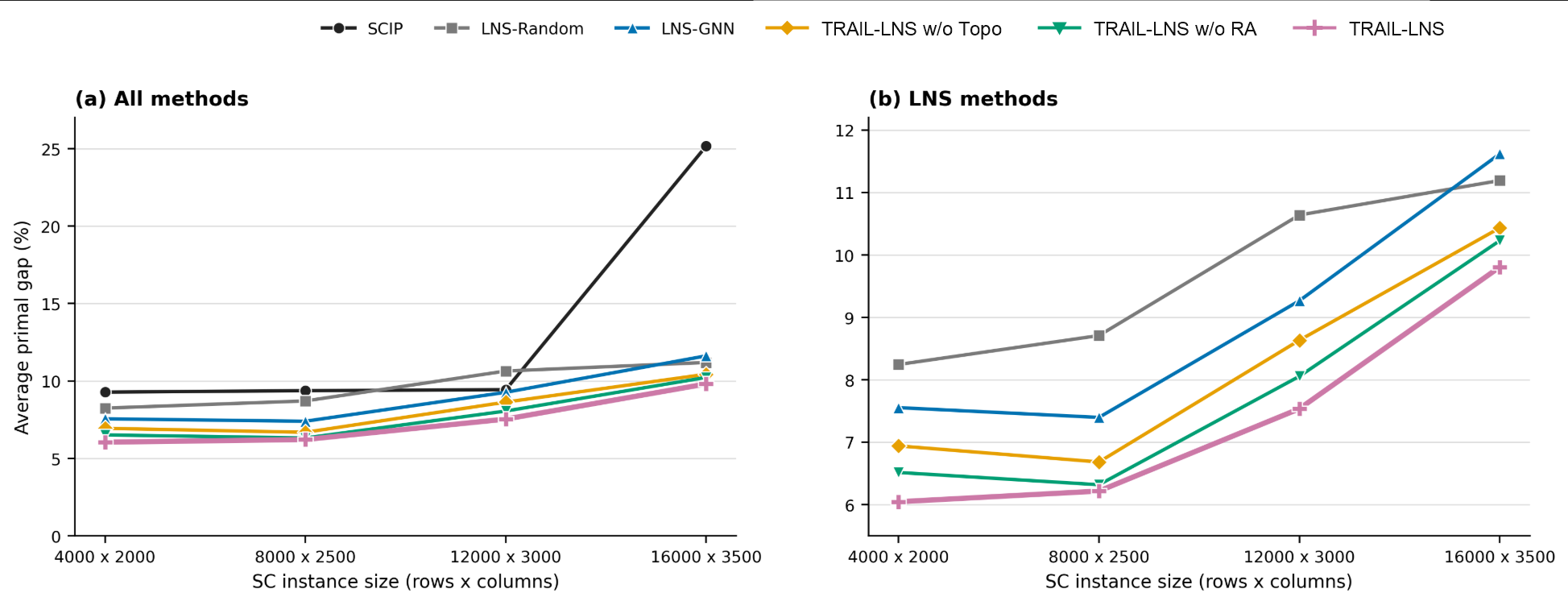}
  \caption{Large-scale SC transfer summary. Panel (a) compares all
  methods, including SCIP; panel (b) zooms in on LNS-based methods. The
  full TRAIL-LNS model gives the lowest average final gap at every
  tested size.}
  \label{fig:sc_large_scale_summary}
\end{figure}

\FloatBarrier

Figure~\ref{fig:sc_large_scale_summary} makes the scale effect easier
to read. In panel (a), SCIP is competitive on the first three larger
sizes but jumps to a much larger final gap on $16000\times3500$. The
learned LNS methods do not show the same jump. Panel (b) removes SCIP
from the scale of the plot and reveals the ordering among learned
policies: TRAIL-LNS is best at each size, TRAIL-LNS w/o RA is consistently
second, and TRAIL-LNS w/o Topo improves over the plain LNS-GNN baseline. Because all
learned policies are evaluated outside their training size, these gains
are evidence of transfer rather than a result of retraining on the
larger generators.

\begin{figure}[!ht]
  \centering
  \begin{minipage}[t]{0.48\linewidth}
    \centering
    \includegraphics[width=0.96\linewidth]{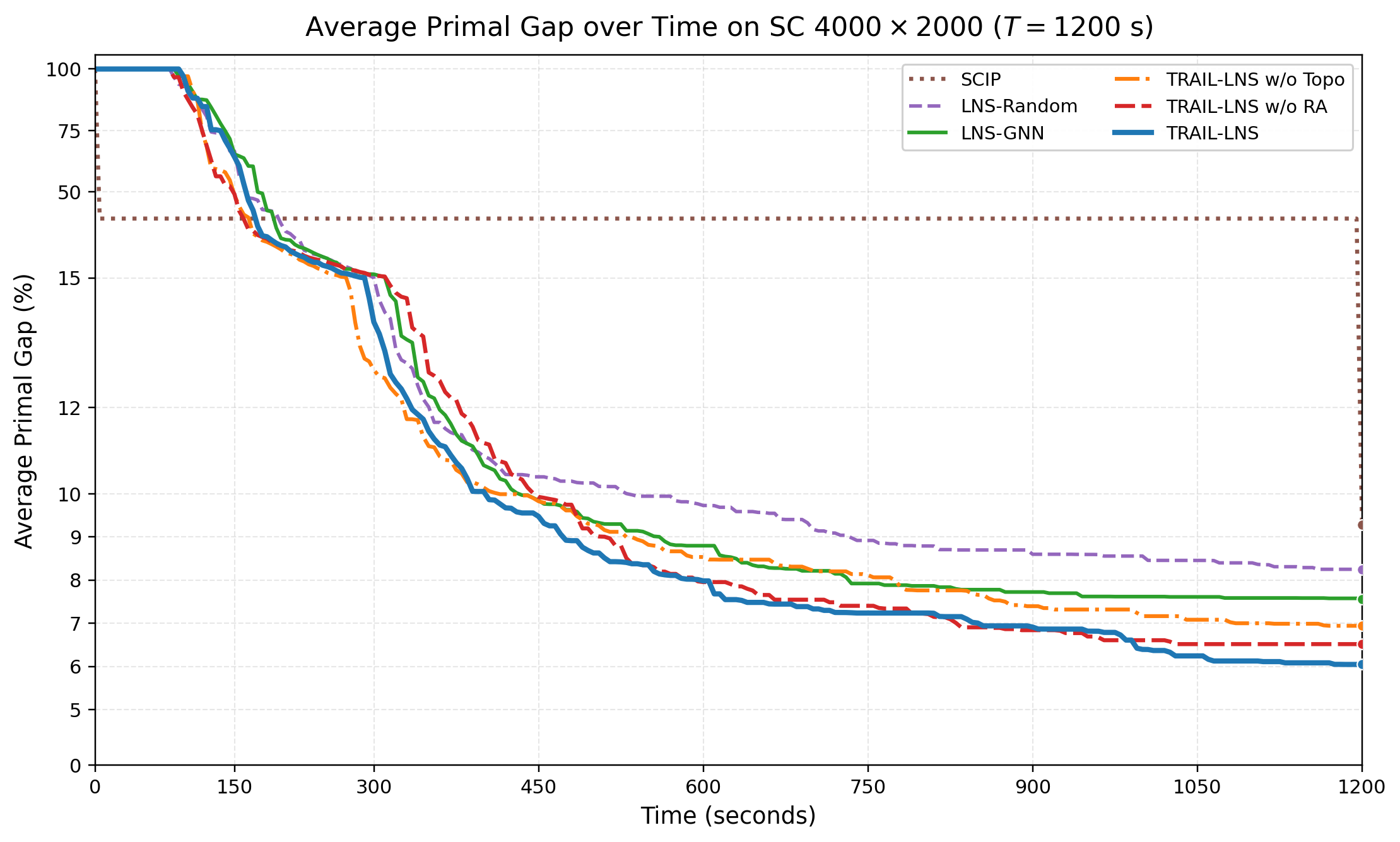}\\
    {\small (a) $4000\times2000$}
  \end{minipage}\hfill
  \begin{minipage}[t]{0.48\linewidth}
    \centering
    \includegraphics[width=0.96\linewidth]{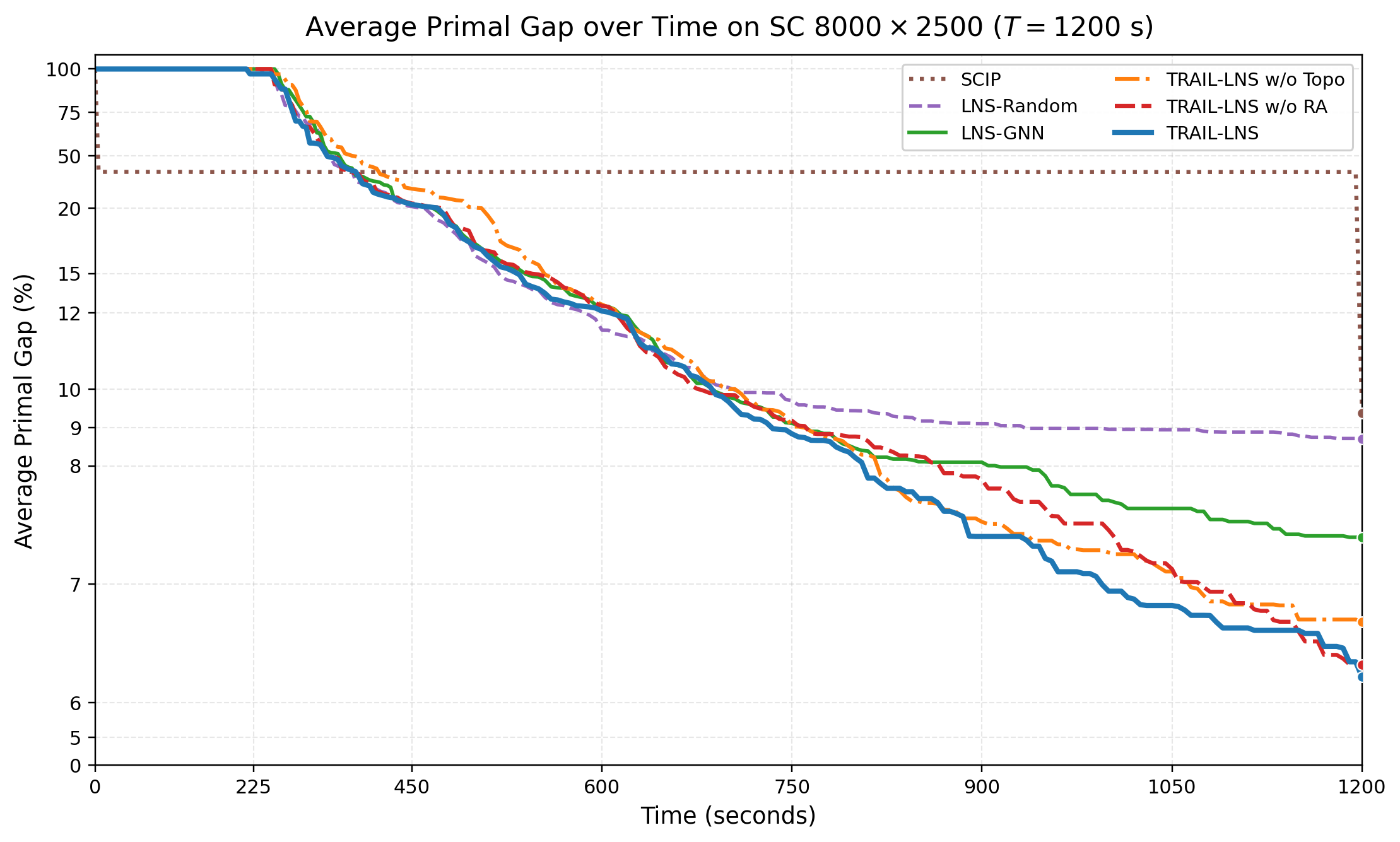}\\
    {\small (b) $8000\times2500$}
  \end{minipage}

  \begin{minipage}[t]{0.48\linewidth}
    \centering
    \includegraphics[width=0.96\linewidth]{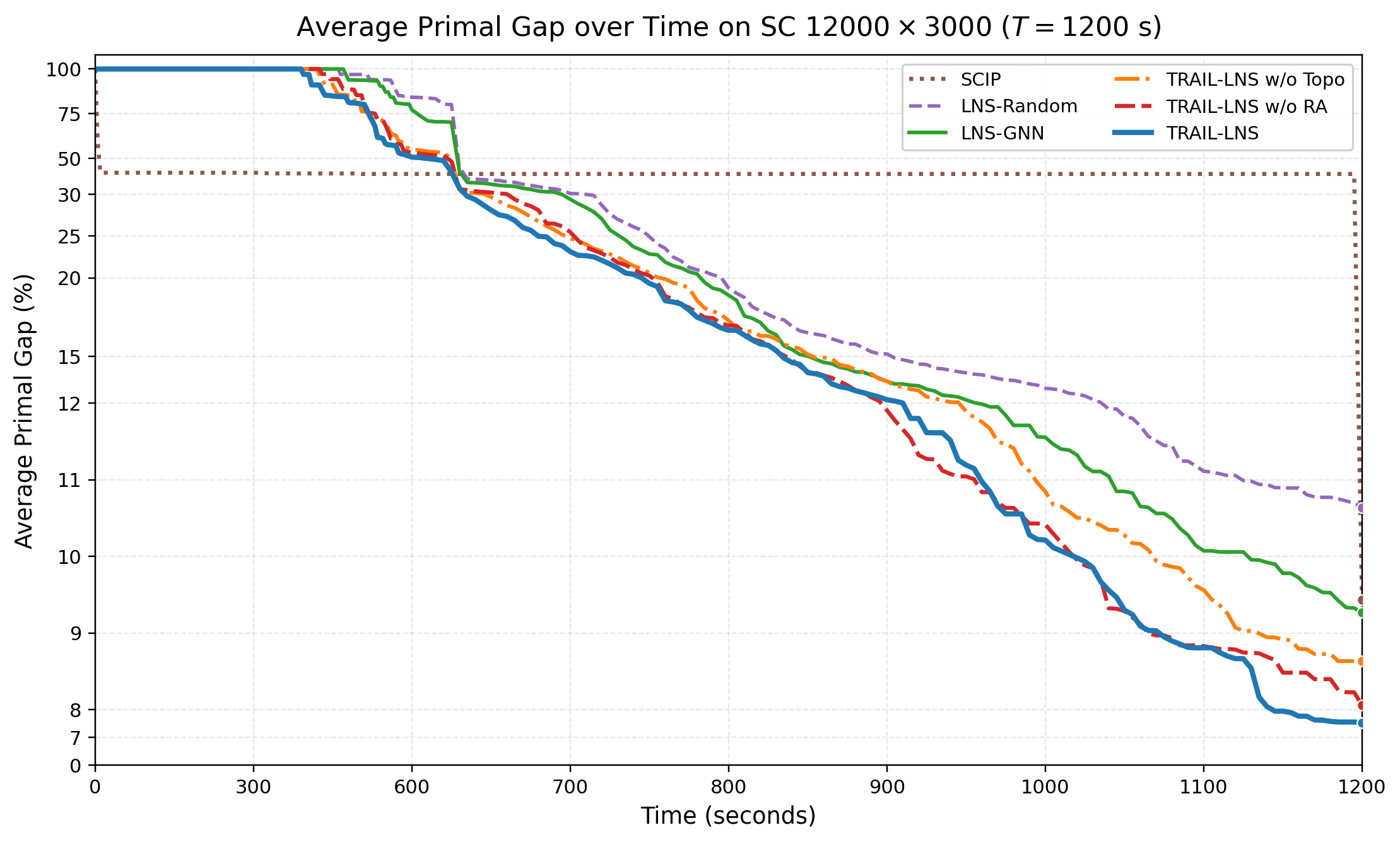}\\
    {\small (c) $12000\times3000$}
  \end{minipage}\hfill
  \begin{minipage}[t]{0.48\linewidth}
    \centering
    \includegraphics[width=0.96\linewidth]{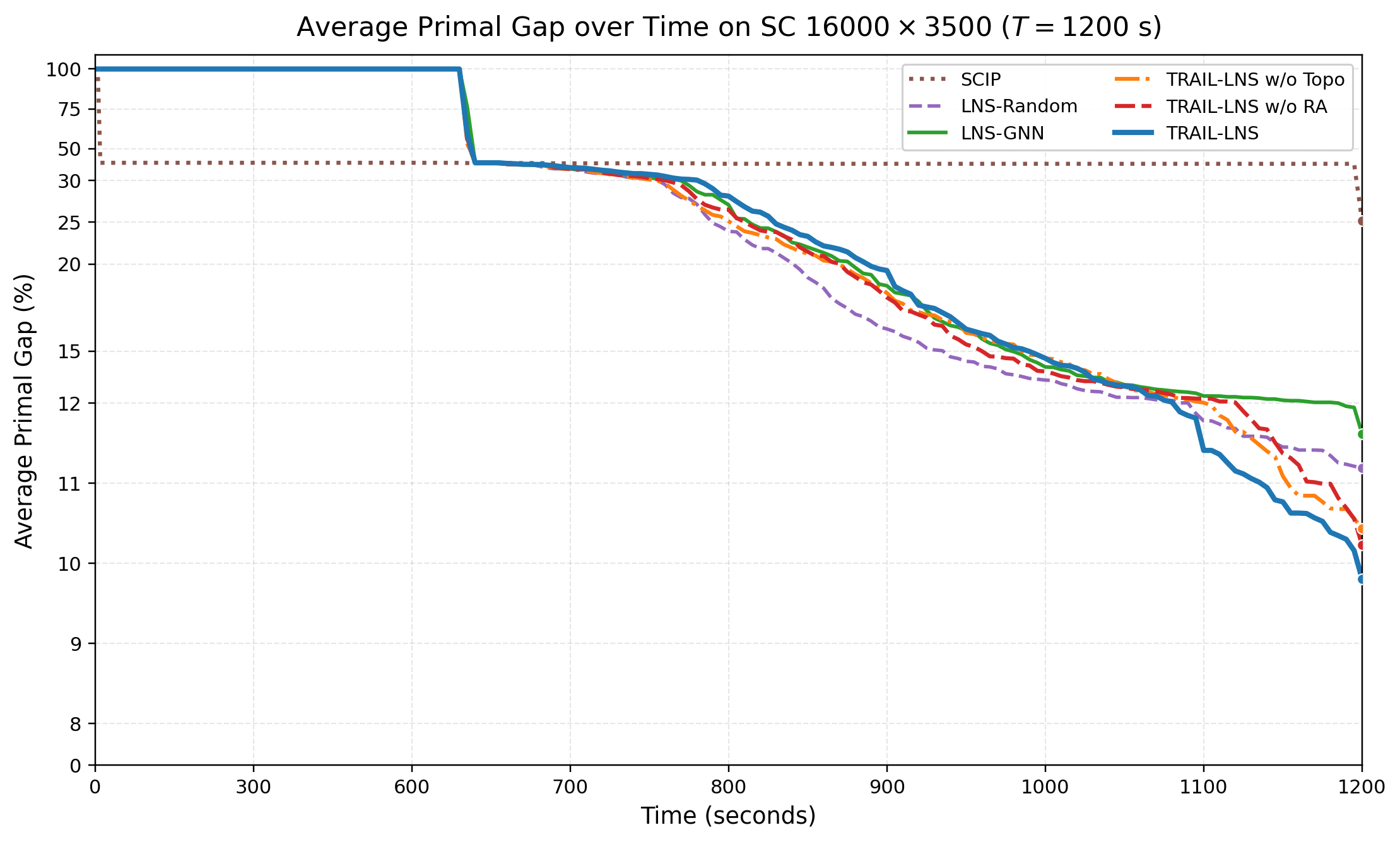}\\
    {\small (d) $16000\times3500$}
  \end{minipage}
  \caption{Mean primal-gap trajectories on larger SC instances. The
  curves show that TRAIL-LNS continues making late-budget progress and
  attains the lowest final gap across all four transfer sizes.}
  \label{fig:sc_large_scale_trajectories}
\end{figure}

\FloatBarrier

The trajectory plots in
Figure~\ref{fig:sc_large_scale_trajectories} add information that the final
table cannot show. On the smaller transfer sizes, all learned policies
start reducing the gap after the initial search phase, but TRAIL-LNS
keeps making late-budget progress and finishes lowest. On
$16000\times3500$, the learned methods stay close for much of the middle
of the run and separate near the end; TRAIL-LNS gets the largest
benefit from those late repair iterations. This is the behavior expected
from the two proposed components: topology helps select neighborhoods
with more global effect, and constraint sensitivity biases the policy
toward neighborhoods that the solver can repair.

\begin{figure}[!ht]
  \centering
  \begin{minipage}[t]{0.48\linewidth}
    \centering
    \includegraphics[width=0.88\linewidth]{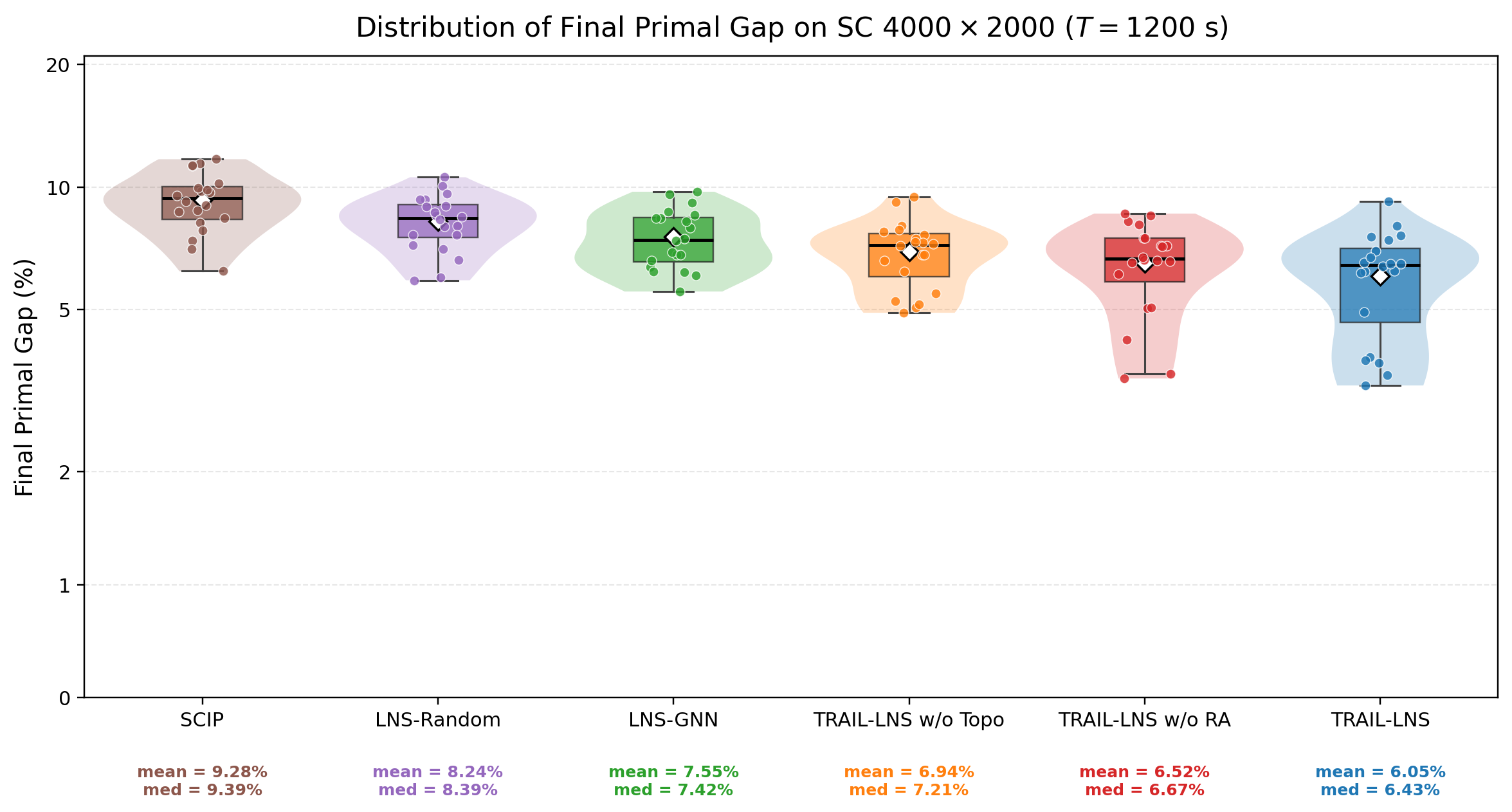}\\
    {\small (a) $4000\times2000$}
  \end{minipage}\hfill
  \begin{minipage}[t]{0.48\linewidth}
    \centering
    \includegraphics[width=0.88\linewidth]{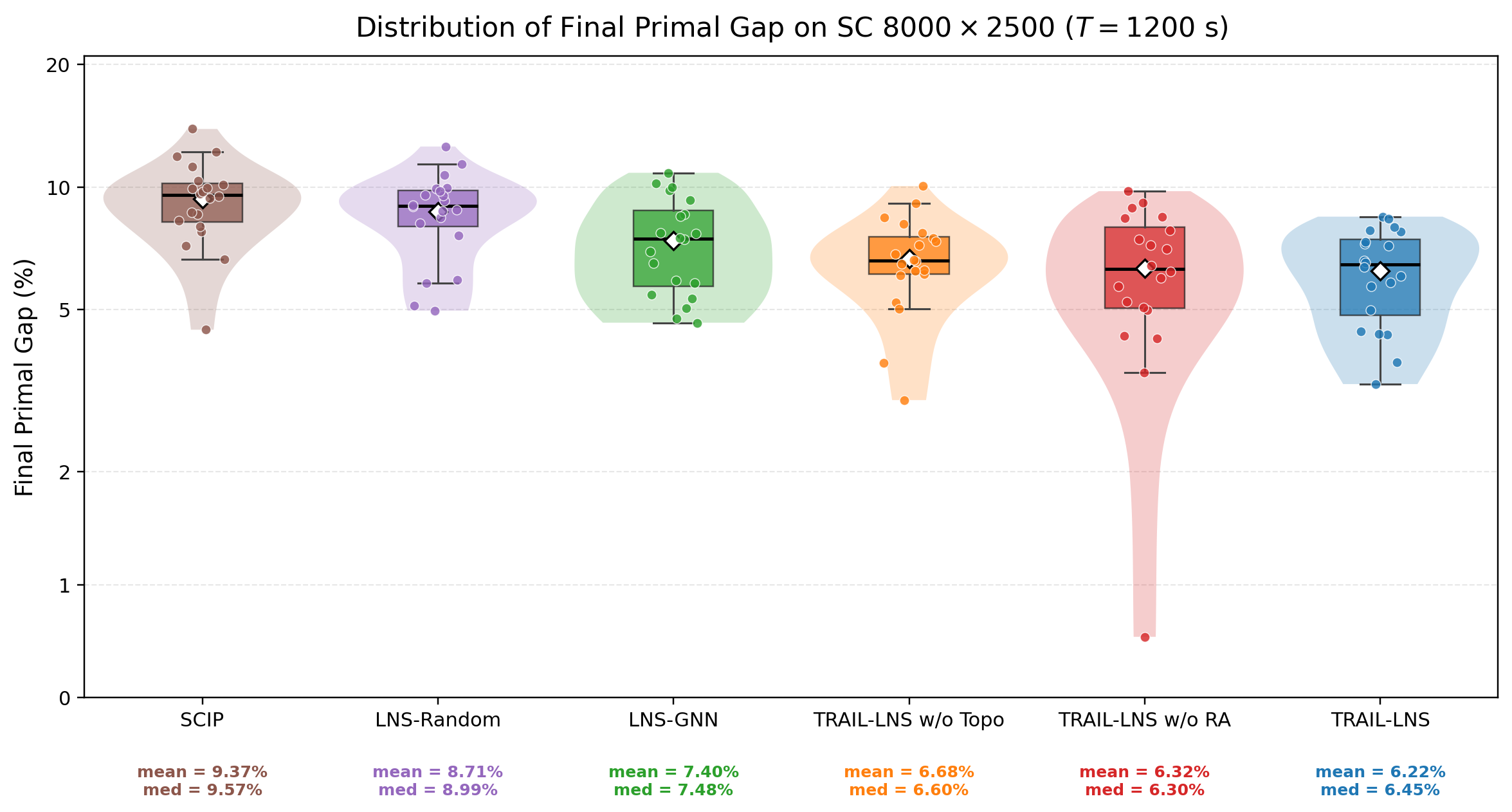}\\
    {\small (b) $8000\times2500$}
  \end{minipage}

  \begin{minipage}[t]{0.48\linewidth}
    \centering
    \includegraphics[width=0.88\linewidth]{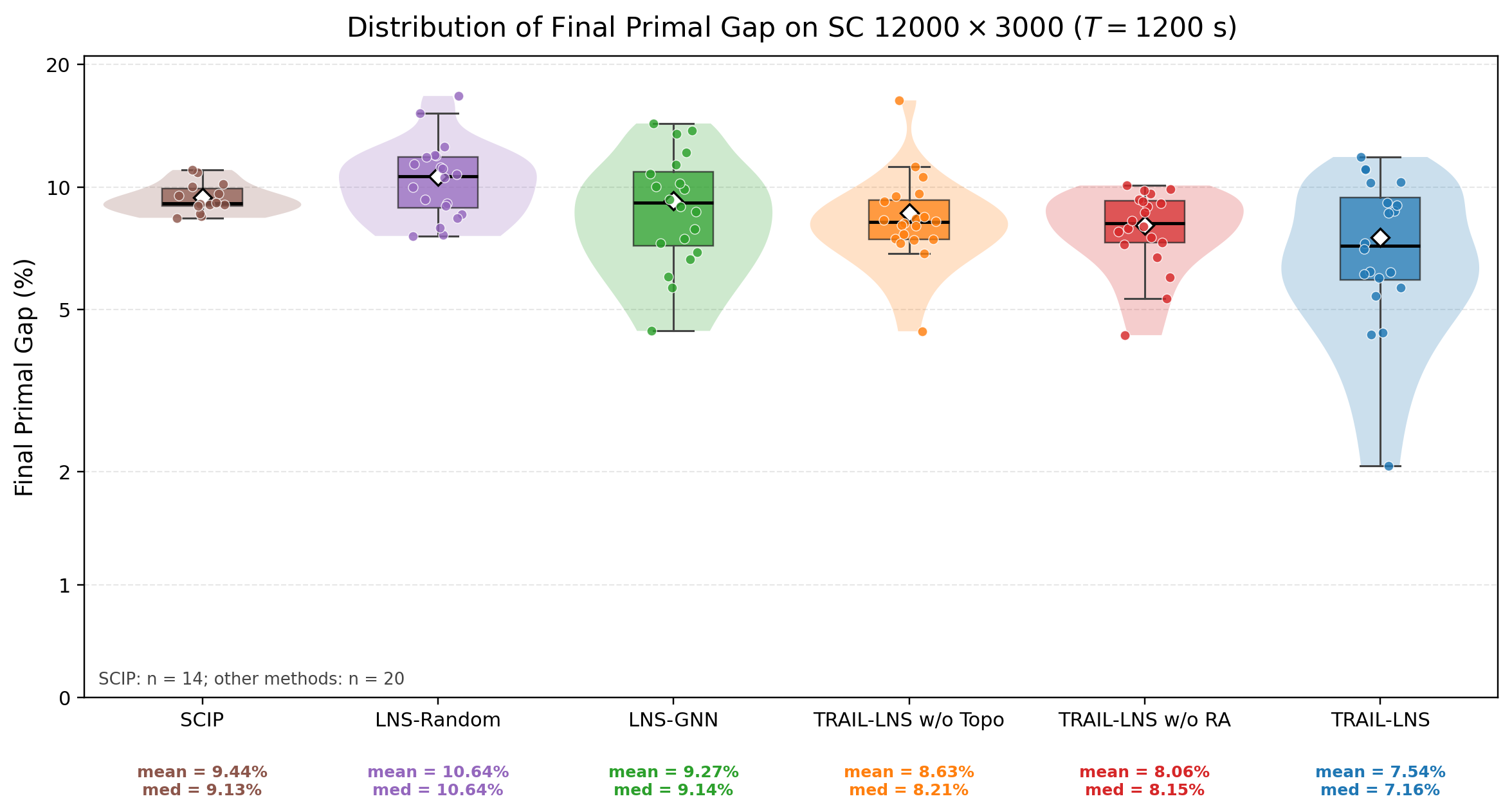}\\
    {\small (c) $12000\times3000$}
  \end{minipage}\hfill
  \begin{minipage}[t]{0.48\linewidth}
    \centering
    \includegraphics[width=0.88\linewidth]{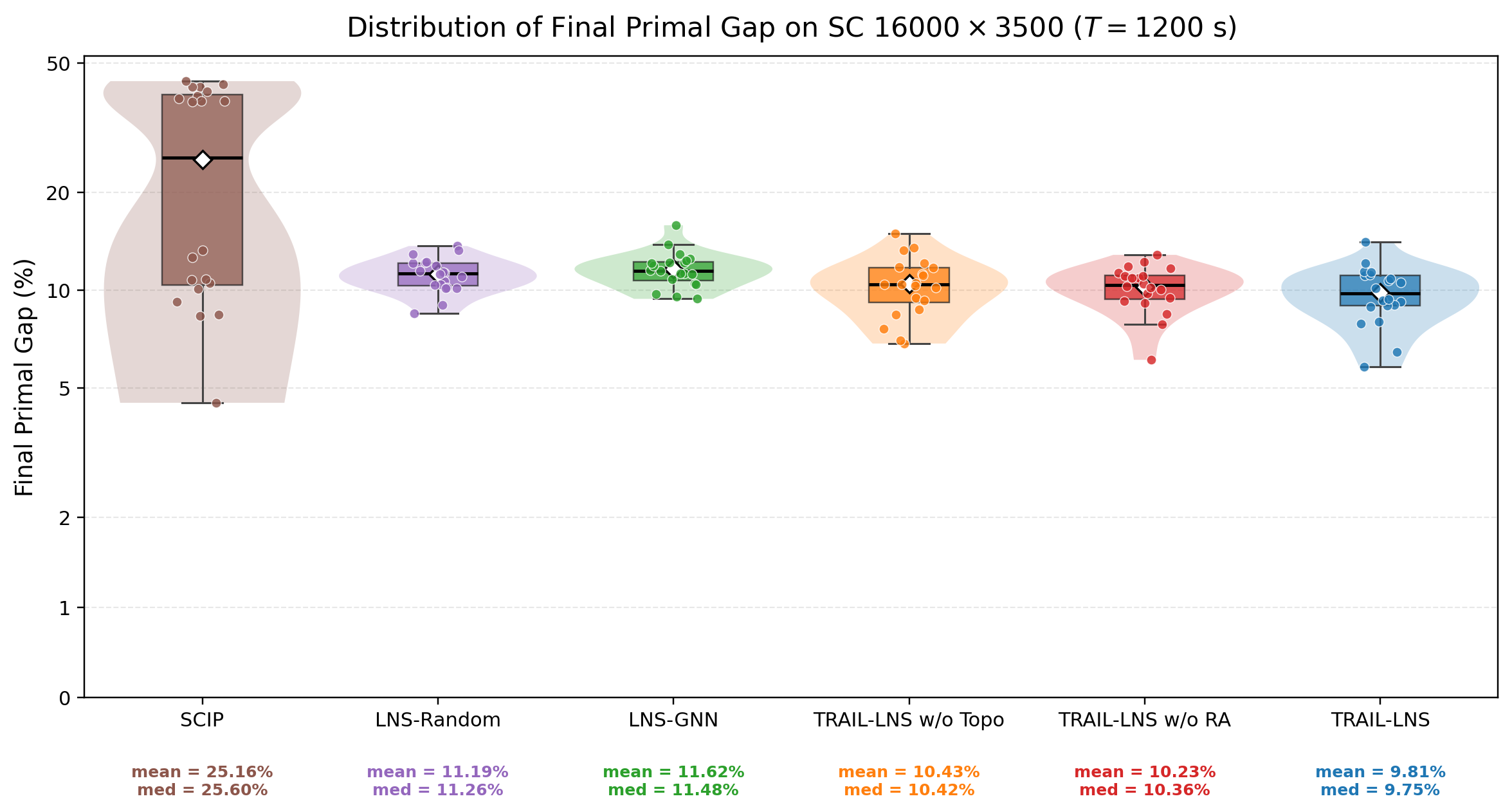}\\
    {\small (d) $16000\times3500$}
  \end{minipage}
  \caption{Distribution of final primal gaps on larger SC instances at
  $T=1200$\,s. TRAIL-LNS lowers the center of the distribution across
  the larger sizes, rather than relying only on a few unusually easy
  runs.}
  \label{fig:sc_large_scale_distributions}
\end{figure}

\FloatBarrier

The distribution plots in
Figure~\ref{fig:sc_large_scale_distributions} provide a run-level view
of the same transfer behavior. On $4000\times2000$, TRAIL-LNS shifts
the final-gap distribution below LNS-GNN and LNS-Random while remaining
competitive with TRAIL-LNS w/o RA on the easier runs. On $16000\times3500$,
SCIP becomes highly variable, with many runs retaining large gaps, while
the learned LNS methods are more concentrated. TRAIL-LNS
achieves the lowest mean at every tested size and the lowest median at
three of the four sizes. At $8000\times2500$, TRAIL-LNS w/o RA has a
slightly lower median than the full model ($6.30\%$ versus $6.45\%$),
while TRAIL-LNS retains the lower mean gap ($6.22\%$ versus $6.32\%$).
Overall, the distributions support a broad central-tendency advantage,
with this small median exception at $8000\times2500$.

To quantify the component contributions, we compute the relative
improvement from method \(A\) to method \(B\) as
\begin{equation}
\mathrm{RI}(A\to B)
=
\frac{\mathrm{Gap}(A)-\mathrm{Gap}(B)}{\mathrm{Gap}(A)}
\times 100\%.
\label{eq:large_scale_ri}
\end{equation}
A positive value means that method \(B\) achieves a lower final primal
gap than method \(A\). The comparisons used in the component analysis
are summarized in Table~\ref{tab:sc_large_scale_comparisons}.

\begin{table}[!htbp]
  \caption{Comparisons used to interpret the large-scale SC component
  analysis in Figure~\ref{fig:sc_large_scale_components}.}
  \centering
  \small
  \setlength{\tabcolsep}{6pt}
  \begin{tabular}{l l l}
    \toprule
    Panel & Component measured & Comparison \\
    \midrule
    (a) & RA only & LNS-GNN $\to$ TRAIL-LNS w/o Topo \\
    (a) & Topology only & LNS-GNN $\to$ TRAIL-LNS w/o RA \\
    (a) & Full model & LNS-GNN $\to$ TRAIL-LNS \\
    \midrule
    (b) & Topology added to RA & TRAIL-LNS w/o Topo $\to$ TRAIL-LNS \\
    (b) & RA added to topology & TRAIL-LNS w/o RA $\to$ TRAIL-LNS \\
    \bottomrule
  \end{tabular}
  \label{tab:sc_large_scale_comparisons}
\end{table}

\begin{figure}[!ht]
  \centering
  \includegraphics[width=0.72\linewidth]{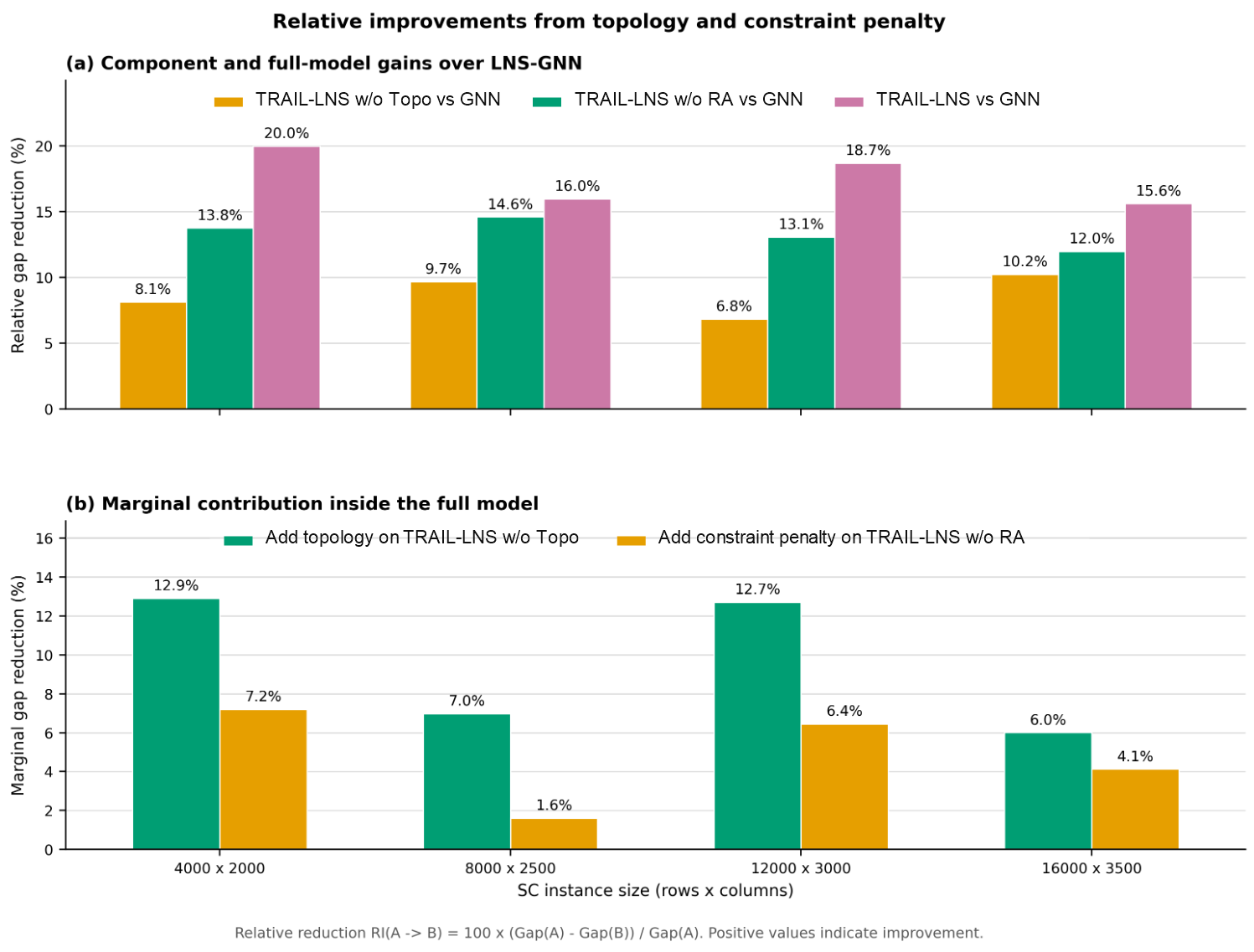}
  \caption{Relative gap reductions produced by topology and
  repair-aware (RA) training on larger SC instances. Higher values
  indicate larger improvements under Eq.~\eqref{eq:large_scale_ri}.}
  \label{fig:sc_large_scale_components}
\end{figure}

Table~\ref{tab:sc_large_scale_comparisons} defines the comparisons used to separate the two component contributions in the large-scale transfer study. Panel~(a) measures the standalone gains of RA, topology, and the full model against the common LNS-GNN baseline, whereas panel~(b) measures the marginal gain from adding either branch when the other branch is already present. This comparison design distinguishes each component's individual contribution from their complementarity and provides the appropriate basis for interpreting the relative reductions in Figure~\ref{fig:sc_large_scale_components}.

\FloatBarrier

Figure~\ref{fig:sc_large_scale_components} checks whether the two
branches still matter after the size shift. Relative to LNS-GNN, TRAIL-LNS w/o Topo
improves the final gap by $6.8$--$10.2\%$, TRAIL-LNS w/o RA improves it by
$12.0$--$14.6\%$, and the full TRAIL-LNS model improves it by
$15.6$--$20.0\%$ across the four larger sizes. The marginal comparison
inside the full model is stricter: adding topology on top of RA yields a
further $6.0$--$12.9\%$ reduction, and adding RA on top of topology
yields a further $1.6$--$7.2\%$ reduction. Topology is the larger
contributor in this experiment, but the RA contribution remains positive
at every size. The
transfer experiment therefore gives a second check on complementarity:
the combined model scales better than either component alone.

\subsection{MIPLIB 2017}
\label{app:results-miplib}

This subsection reports the primal metrics on the MIPLIB test cohort. Table~\ref{tab:miplib_gap_at_t} traces the mean primal gap over time, Table~\ref{tab:miplib_final} gives the final primal-gap distribution, and Table~\ref{tab:miplib_ttg} summarises time-to-gap at four thresholds.

\begin{table}[!htbp]
 \caption{MIPLIB~2017 test cohort, $T=500$\,s: mean primal gap
 at $t$ (Metric~1, lower is better). LLM-LNS has the smallest gap at
 $60$\,s, while TRAIL-LNS attains the lowest gap from $120$\,s onward.}
  \centering
  \small
  \begin{tabular}{l c c c c c c c}
    \toprule
    Time & SCIP & LNS-Random & LNS-GNN & LLM-LNS & CL-LNS & TRAIL-LNS w/o RA & TRAIL-LNS \\
    \midrule
     60\,s & 33.29\% & 28.03\% & \underline{19.58\%} & \textbf{18.10\%} & 31.76\% & 22.35\% & 21.02\% \\
    120\,s & 26.25\% & 12.41\% & \underline{10.91\%} & 12.79\% & 28.43\% & \underline{10.91\%} &  \textbf{9.15\%} \\
    300\,s & 11.93\% &  7.46\% &  7.31\% &  7.69\% & \underline{5.88\%} &  6.48\% &  \textbf{5.64\%} \\
    500\,s &  6.90\% &  4.96\% &  3.62\% &  6.78\% &  4.69\% &  \underline{2.65\%} &  \textbf{1.82\%} \\
    \bottomrule
  \end{tabular}
  \label{tab:miplib_gap_at_t}
\end{table}

Table~\ref{tab:miplib_gap_at_t} traces how the mean primal-gap ranking changes over the $500$~s MIPLIB evaluation. LLM-LNS leads at $60$~s with an $18.10\%$ gap, whereas TRAIL-LNS is lowest from $120$~s onward, reaching $9.15\%$, $5.64\%$, and $1.82\%$ at $120$, $300$, and $500$~s, respectively; at the final checkpoint, TRAIL-LNS w/o RA ($2.65\%$) and TRAIL-LNS both improve on LNS-GNN ($3.62\%$). Thus, the early-time ordering is dataset dependent, but the late-budget results support the value of topology and the additional RA component on this heterogeneous cohort.

\begin{table}[!htbp]
 \caption{MIPLIB~2017 final primal gap (Metric~3, lower is better),
 reported on the full test cohort with multi-seed distribution statistics
 for methods with available trajectory statistics.}
  \centering
  \small
  \setlength{\tabcolsep}{4pt}
  \begin{tabular}{l c c c c c c c}
    \toprule
     & SCIP & LNS-Random & LNS-GNN & LLM-LNS & CL-LNS & TRAIL-LNS w/o RA & TRAIL-LNS \\
    \midrule
    Mean       &  6.90\% & 4.96\% & 3.62\% & 6.78\% & 4.69\% & \underline{2.65\%} & \textbf{1.82\%} \\
    Median     &  0.00\% & 1.14\% & 0.91\% & 2.81\% & 0.50\% & 0.57\% & 0.26\% \\

    Min        &  0.00\% & 0.00\% & 0.00\% & 0.00\% & 0.00\% & 0.00\% & 0.00\% \\
    Max        & 66.00\% & 100.00\% & 20.00\% & 30.34\% & 52.76\% & 18.64\% & 20.63\% \\
    \bottomrule
  \end{tabular}
  \label{tab:miplib_final}
\end{table}

Table~\ref{tab:miplib_final} summarizes the final-gap distribution over the MIPLIB test cohort. TRAIL-LNS has the lowest mean gap overall ($1.82\%$) and the lowest median among the learned methods ($0.26\%$),  but its maximum gap ($20.63\%$) is higher than those of TRAIL-LNS w/o RA ($18.64\%$) and LNS-GNN ($20.00\%$). These results support improved average and typical-case performance for TRAIL-LNS among the learned approaches, but they do not establish uniformly lower dispersion or a uniformly better worst case.

\begin{table}[!htbp]
 \caption{MIPLIB~2017 time-to-gap in seconds (Metric~2, lower is
 better). In parentheses: fraction of the test cohort that reaches
 the target gap within the $500$\,s budget; for unreached instances
 the time-to-gap is set equal to the budget.}
  \centering
  \scriptsize
  \resizebox{\linewidth}{!}{%
  \begin{tabular}{l c c c c c c c}
    \toprule
    Gap   & SCIP         & LNS-Random   & LNS-GNN      & LLM-LNS      & CL-LNS      & TRAIL-LNS w/o RA      & TRAIL-LNS \\
    \midrule
    10.0\% & 205\,s (83\%) & 113\,s (86\%) & 106\,s (85\%) & 162\,s (79\%) & 161\,s (84\%) & \underline{100\,s (90\%)} & \textbf{84\,s (95\%)} \\
     5.0\% & 234\,s (79\%) & 176\,s (73\%) & 162\,s (74\%) & 270\,s (54\%) & 202\,s (77\%) & \underline{145\,s (79\%)} & \textbf{131\,s (85\%)} \\
     1.0\% & 297\,s (68\%) & 309\,s (45\%) & 302\,s (51\%) & 376\,s (32\%) & 297\,s (57\%) & \underline{269\,s (60\%)} & \textbf{248\,s (73\%)} \\
     0.5\% & 308\,s (58\%) & 355\,s (35\%) & 321\,s (43\%) & 385\,s (30\%) & 322\,s (49\%) & \underline{306\,s (48\%)} & \textbf{278\,s (60\%)} \\
    \bottomrule
  \end{tabular}%
  }
  \label{tab:miplib_ttg}
\end{table}

Table~\ref{tab:miplib_ttg} compares both the mean time to each target gap and the fraction of the MIPLIB cohort that reaches that target within $500$~s. At the $1.0\%$ threshold, TRAIL-LNS reduces the mean time from $302$~s for LNS-GNN to $248$~s ($17.9\%$) while increasing coverage from $51\%$ to $73\%$; at $0.5\%$, it also has the shortest mean time ($278$~s) and the largest reach fraction ($60\%$). The tested LLM-LNS configuration has lower strict-threshold coverage than LNS-GNN, so the table supports the strongest speed--coverage trade-off for TRAIL-LNS on this cohort without implying a general limitation of all LLM-based heuristics.

% ========== Primal integral (Metric~4) 閳?commented out ==========
%\begin{table}[!htbp]
% \caption{MIPLIB~2017 mean primal integral (Metric~4, lower is better).
% TRAIL-LNS attains the lowest PI on the full cohort.}
%  \centering
%  \small
%  \begin{tabular}{l c c c c c c}
%    \toprule
%     & SCIP & LNS-Random & LNS-GNN & LLM-LNS & TRAIL-LNS w/o RA & TRAIL-LNS \\
%    \midrule
%    All Mean      &  92.66 &  88.59 &  60.90 &  52.45 &  55.34 & \textbf{50.66} \\
%    \bottomrule
%  \end{tabular}
%  \label{tab:miplib_pi}
%\end{table}
%
%\begin{figure}[!htbp]
%  \centering
%  \includegraphics[width=0.95\linewidth]{miplib_metric4.png}
%  \caption{Evolution of the mean primal integral on MIPLIB~2017.
%  On the full cohort TRAIL-LNS accumulates the smallest integral
%  across the entire time horizon.}
%  \label{fig:miplib_metric4}
%\end{figure}
% ========== End primal integral ==========

\subsection{OR-Library CFLP Large}
\label{app:results-cflp}

This subsection reports the primal metrics on the OR-Library CFLP Large test cohort under $T = 500$~s. Table~\ref{tab:cflp_summary} gives the final primal-gap distribution statistics, Table~\ref{tab:cflp_gap_at_t} traces the mean primal gap at fixed time points, and Table~\ref{tab:cflp_ttg} reports time-to-gap at five thresholds (down to $0.5\%$). On the strict $1\%$ and $0.5\%$ thresholds, CL-LNS does not have the strongest time-to-threshold results, while TRAIL-LNS still improves the reach fraction over the topology-only ablation, TRAIL-LNS w/o RA.

\begin{table}[!htbp]
 \caption{OR-Library CFLP Large ($100\times1000$, $T=500$\,s):
 final primal gap statistics over multiple random seeds (the headline
 mean  is also shown in Table~1 of the main text).}
  \centering
  \small
  \begin{tabular}{l c c c c}
    \toprule
    Method & Mean & Median  & Min & Max \\
    \midrule
    SCIP & 81.86\% & 80.11\%  & 76.89\% & 90.02\% \\
    LNS-Random & 9.26\% & 6.89\%  & 1.62\% & 29.15\% \\
    LNS-GNN & 5.02\% & 2.72\%  & 1.11\% & 31.88\% \\
    LLM-LNS & \underline{2.42\%} & 2.34\%  & 0.00\% & 7.56\% \\
    CL-LNS & 7.37\% & 2.01\%  & 0.00\% & 43.92\% \\
    TRAIL-LNS w/o RA & 2.73\% & 2.34\%  & 0.00\% & 17.57\% \\
    TRAIL-LNS & \textbf{2.20\%} & 1.70\%  & 0.00\% & 6.44\% \\
    \bottomrule
  \end{tabular}
  \label{tab:cflp_summary}
\end{table}

Table~\ref{tab:cflp_summary} reports the final primal-gap summary for the CFLP Large cohort. TRAIL-LNS has the lowest mean ($2.20\%$), median ($1.70\%$), and maximum ($6.44\%$), compared with $2.42\%$, $2.34\%$, and $7.56\%$ for LLM-LNS and $2.73\%$, $2.34\%$, and $17.57\%$ for TRAIL-LNS w/o RA. The table therefore supports an improvement in average, typical, and observed upper-tail gap for TRAIL-LNS relative to its closest competitors, but not superiority on every dispersion statistic.

\begin{table}[!htbp]
 \caption{OR-Library CFLP Large: mean primal gap at $t$
 (Metric~1, lower is better; best in bold).}
  \centering
  \small
  \begin{tabular}{l c c c c c c c}
    \toprule
    Time & SCIP & LNS-Random & LNS-GNN & LLM-LNS & CL-LNS & TRAIL-LNS w/o RA & TRAIL-LNS \\
    \midrule
     30\,s & 81.93\% & 17.61\% & 21.02\% & 38.19\% & 64.01\% & 16.05\% & \textbf{14.18\%} \\
     60\,s & 81.93\% & 14.70\% & 14.93\% & 25.89\% & 48.31\% & 11.01\% & \textbf{10.51\%} \\
    120\,s & 81.90\% & 12.54\% &  9.75\% & \textbf{ 5.60\%} & 33.43\% &  6.44\% &  7.33\% \\
    200\,s & 81.86\% & 11.40\% &  7.16\% & \textbf{ 3.95\%} & 21.69\% &  5.15\% &  6.24\% \\
    300\,s & 81.86\% & 10.37\% &  5.43\% & \textbf{ 3.21\%} & 17.61\% &  4.31\% &  4.27\% \\
    500\,s & 81.86\% &  9.26\% &  5.02\% &  2.42\% &  7.37\% &  2.73\% & \textbf{ 2.20\%} \\
    \bottomrule
  \end{tabular}
  \label{tab:cflp_gap_at_t}
\end{table}

Table~\ref{tab:cflp_gap_at_t} shows that the CFLP methods have distinct temporal performance profiles. TRAIL-LNS has the lowest mean gap at $30$ and $60$~s ($14.18\%$ and $10.51\%$), LLM-LNS leads at $120$, $200$, and $300$~s ($5.60\%$, $3.95\%$, and $3.21\%$), and TRAIL-LNS regains the lead by $500$~s with a $2.20\%$ gap versus $2.42\%$ for LLM-LNS. The observed crossover supports a late-budget advantage for TRAIL-LNS on CFLP, while the $30$~s checkpoint alone does not identify what occurs in the first LNS iteration or establish a causal explanation for the early difference.

\begin{table}[!htbp]
 \caption{OR-Library CFLP Large time-to-gap in seconds (Metric~2,
 lower is better). In parentheses: fraction of (instance, run)
 pairs that reach the target gap within $500$\,s.}
  \centering
  \scriptsize
  \resizebox{\linewidth}{!}{%
  \begin{tabular}{l c c c c c c c}
    \toprule
    Gap & SCIP & LNS-Random & LNS-GNN & LLM-LNS & CL-LNS & TRAIL-LNS w/o RA & TRAIL-LNS \\
    \midrule
    10.0\% & 500\,s (0\%)  & 214\,s (75\%) & 142\,s (88\%) & \underline{82\,s (100\%)} & 327\,s (78\%) & \textbf{81\,s (97\%)} & 94\,s (100\%) \\
     5.0\% & 500\,s (0\%)  & 416\,s (29\%) & 217\,s (83\%) & \underline{185\,s (94\%)} & 335\,s (69\%) & \textbf{165\,s (92\%)} & 208\,s (82\%) \\
     2.0\% & 500\,s (0\%)  & 482\,s (4\%)  & 433\,s (29\%) & 405\,s (39\%) & 422\,s (50\%) & \underline{383\,s (44\%)} & \textbf{357\,s (60\%)} \\
     1.0\% & 500\,s (0\%)  & 500\,s (0\%)  & 500\,s (0\%)  & \textbf{451\,s (25\%)} & 484\,s (19\%) & \underline{455\,s (18\%)} & 456\,s (22\%) \\
     0.5\% & 500\,s (0\%)  & 500\,s (0\%)  & 500\,s (0\%)  & 471\,s (14\%) & 497\,s (14\%) & \underline{469\,s (8\%)} & \textbf{469\,s (17\%)} \\
    \bottomrule
  \end{tabular}%
  }
  \label{tab:cflp_ttg}
\end{table}

Table~\ref{tab:cflp_ttg} reports mean time and reach fraction as complementary measures of CFLP threshold attainment. TRAIL-LNS w/o RA is fastest at the $10.0\%$ and $5.0\%$ thresholds ($81$ and $165$~s), TRAIL-LNS is fastest and has the highest coverage at $2.0\%$ ($357$~s, $60\%$), LLM-LNS is fastest at $1.0\%$ ($451$~s), and TRAIL-LNS w/o RA and TRAIL-LNS tie after rounding at $0.5\%$ ($469$~s) while TRAIL-LNS reaches more runs ($17\%$ versus $8\%$). Across the topology-conditioned pair, TRAIL-LNS raises coverage at $2.0\%$, $1.0\%$, and $0.5\%$, supporting a strict-threshold coverage benefit from the RA component without claiming universal leadership in mean time.

% ========== Primal integral (Metric~4) 閳?commented out ==========
%\begin{table}[!htbp]
% \caption{OR-Library CFLP Large: mean primal integral at
% $T\in\{60,120,300,500\}$\,s (Metric~4, lower is better).}
%  \centering
%  \small
%  \begin{tabular}{l c c c c c c}
%    \toprule
%    Time & SCIP & LNS-Random & LNS-GNN & LLM-LNS & TRAIL-LNS w/o RA & TRAIL-LNS \\
%    \midrule
%     60\,s &  49.41 & 17.08 & 18.32 & 40.27 & 16.75 & \textbf{14.39} \\
%    120\,s &  98.56 & 25.22 & 25.29 & 51.79 & 21.72 & \textbf{19.30} \\
%    300\,s & 245.92 & 45.55 & 38.48 & 57.92 & 29.19 & \textbf{28.42} \\
%    500\,s & 409.64 & 65.40 & 48.91 & 64.17 & 33.92 & \textbf{32.45} \\
%    \bottomrule
%  \end{tabular}
%  \label{tab:cflp_pi}
%\end{table}
%
%\begin{figure}[!htbp]
%  \centering
%  \includegraphics[width=0.7\linewidth]{cflp_metric4.png}
%  \caption{Evolution of the mean primal integral on OR-Library
%  CFLP Large ($T=500$\,s). TRAIL-LNS accumulates the smallest
%  integral across the entire horizon, with TRAIL-LNS w/o RA consistently
%  second; the margin over LLM-LNS widens monotonically from
%  $\sim$$120$\,s onward.}
%  \label{fig:cflp_metric4}
%\end{figure}
% ========== End primal integral ==========

\section{Ablation supplements}
\label{app:ablation}

\subsection{Stop-gradient in sensitivity prediction and repair quality}
\label{app:ablation-stop-gradient}

The repair-aware loss in the Repair-Aware Constraint Sensitivity subsection of the main text uses
the predicted sensitivity score as a cost in the selection BCE. This
creates a possible shortcut: if gradients from the BCE are allowed to
flow into the sensitivity head, the head can reduce the selection loss
by lowering the predicted costs on variables that are hard to classify,
rather than by matching the structural sensitivity target. The
stop-gradient operation blocks this shortcut. It leaves the sensitivity
head supervised by the MSE target in Eq.~(14), while the
selection head still receives the predicted sensitivity as a fixed
per-variable cost.

To check this effect directly, we train two variants that differ only
in whether the sensitivity score is detached in
Eq.~(15). In the variant without
stop-gradient, we set \(w_i=\hat{s}_i\), so the BCE term also updates
the sensitivity head. We first check whether the sensitivity head still
predicts the structural tightening target, and then check whether the
same change affects the repaired solutions found by the LNS loop.

For each binary variable \(j\), the model predicts \(\hat{s}_j\) and
the target \(s_j^\star\) is computed from the normalized tightening
score in Eq.~(12) with \(\lambda=1\). For an evaluated
instance, we measure sensitivity prediction error as
\begin{equation}
\mathrm{MSE}
=
\frac{1}{N_{\mathrm{bin}}}
\sum_{j=1}^{N_{\mathrm{bin}}}
\left(\hat{s}_j-s_j^\star\right)^2,
\label{eq:stop_gradient_mse}
\end{equation}
where \(N_{\mathrm{bin}}\) is the number of binary variables. We then
average this value over instances in each dataset. The relative MSE
reduction is
\begin{equation}
\mathrm{Reduction}
=
\frac{\mathrm{MSE}_{\mathrm{without}}-\mathrm{MSE}_{\mathrm{with}}}
{\mathrm{MSE}_{\mathrm{without}}}
\times 100\%.
\label{eq:stop_gradient_reduction}
\end{equation}

\begin{table}[!htbp]
  \caption{Ablation of stop-gradient (SG) in sensitivity prediction.
  Lower MSE is better.}
  \centering
  \small
  \setlength{\tabcolsep}{4pt}
  \begin{tabular}{l c c c}
    \toprule
    Dataset & With SG MSE & Without SG MSE & MSE reduction \\
    \midrule
    MIPLIB & \textbf{0.060465} & 0.073558 & 17.80\% \\
    SC     & \textbf{0.048338} & 0.090209 & 46.42\% \\
    CFLP   & \textbf{0.0000421} & 0.068443 & 99.94\% \\
    \bottomrule
  \end{tabular}
  \label{tab:stop_gradient_mse_ablation}
\end{table}

Table~\ref{tab:stop_gradient_mse_ablation} matches the decoupling
argument in
Proposition~1 of the main text. With stop-gradient, the
sensitivity head has lower MSE on all three datasets: the error drops
by $17.80\%$ on MIPLIB, $46.42\%$ on SC, and $99.94\%$ on CFLP. This
shows that detaching the sensitivity score helps the auxiliary head
fit the tightening target used to define repair-aware costs. Without
the detachment, the sensitivity prediction is pulled by the selection
BCE and becomes a less faithful estimate of the structural target.

We then measure whether this mismatch changes the final repaired
solutions. Table~\ref{tab:stop_gradient_gap_ablation} reports the final
primal gap at \(T=500\)~s for the same controlled ablation. The relative
gap reduction is computed from the final gaps as
\begin{equation}
\mathrm{Gap\ Reduction}
=
\frac{\mathrm{Gap}_{\mathrm{without}}-\mathrm{Gap}_{\mathrm{with}}}
{\mathrm{Gap}_{\mathrm{without}}}
\times 100\%.
\label{eq:stop_gradient_gap_reduction}
\end{equation}

\begin{table}[!htbp]
  \caption{Ablation of stop-gradient (SG) on final primal gap at
  \(T=500\)~s. Lower gap is better.}
  \centering
  \small
  \setlength{\tabcolsep}{4pt}
  \begin{tabular}{l c c c}
    \toprule
    Dataset & With SG final gap & Without SG final gap & Gap reduction \\
    \midrule
    MIPLIB & \textbf{1.126\%} & 9.663\% & 88.35\% \\
    SC     & \textbf{4.600\%} & 7.827\% & 41.23\% \\
    CFLP   & \textbf{1.416\%} & 4.441\% & 68.11\% \\
    \bottomrule
  \end{tabular}
  \label{tab:stop_gradient_gap_ablation}
\end{table}

Table~\ref{tab:stop_gradient_gap_ablation} compares final primal gaps with and without stop-gradient under the matched ablation protocol. Adding stop-gradient lowers the gap from $9.663\%$ to $1.126\%$ on MIPLIB, from $7.827\%$ to $4.600\%$ on SC, and from $4.441\%$ to $1.416\%$ on CFLP, corresponding to reductions of $88.35\%$, $41.23\%$, and $68.11\%$, respectively. Thus, stop-gradient is consistently associated with lower final gaps in this controlled comparison, while the absolute values should be interpreted within this protocol rather than compared directly with headline results obtained under a separately aggregated evaluation.

\begin{figure*}[!ht]
  \centering
  \begin{minipage}[t]{0.32\linewidth}
    \centering
    \includegraphics[width=\linewidth]{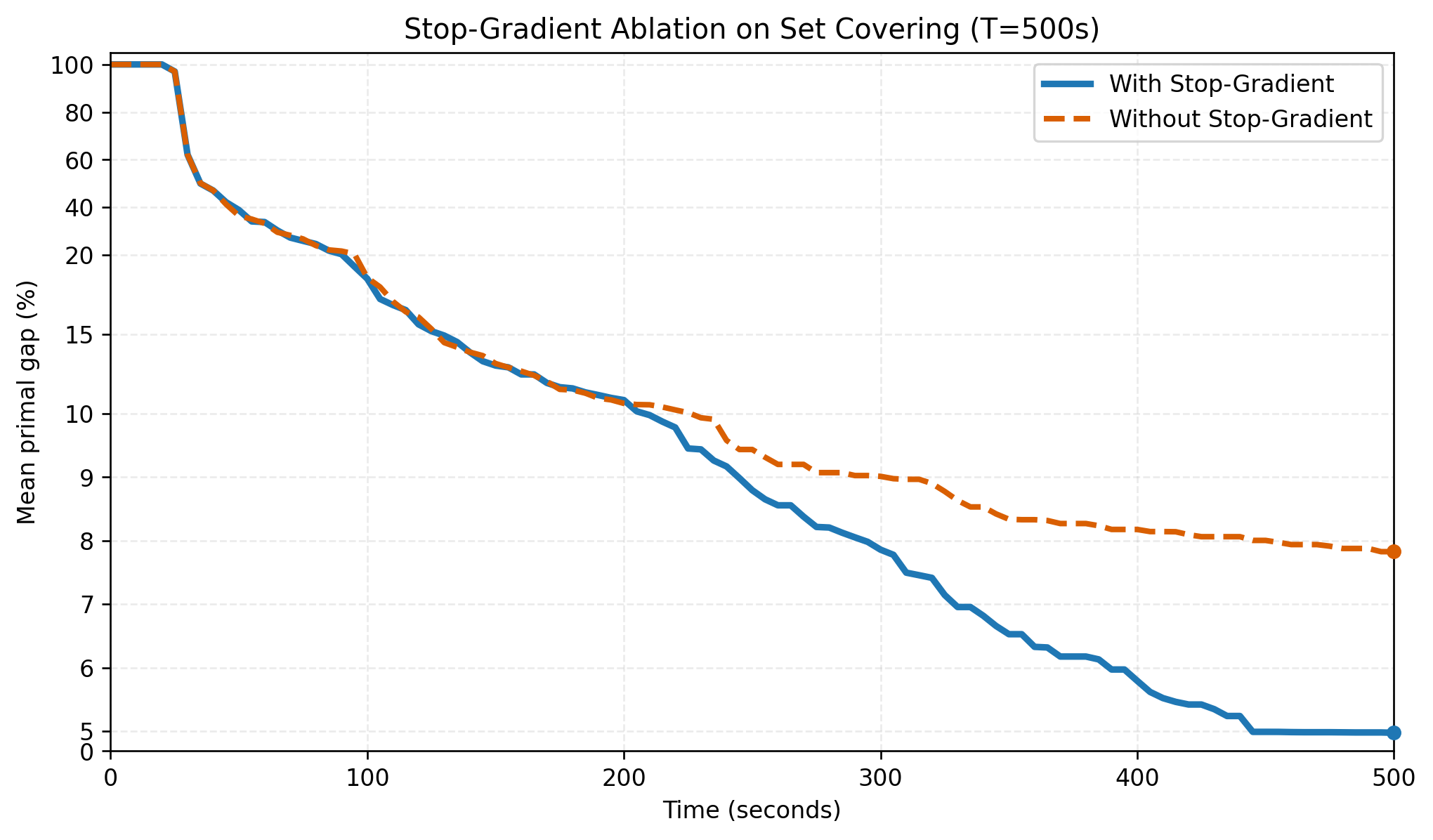}\\
    {\small (a) Set Covering}
  \end{minipage}\hfill
  \begin{minipage}[t]{0.32\linewidth}
    \centering
    \includegraphics[width=\linewidth]{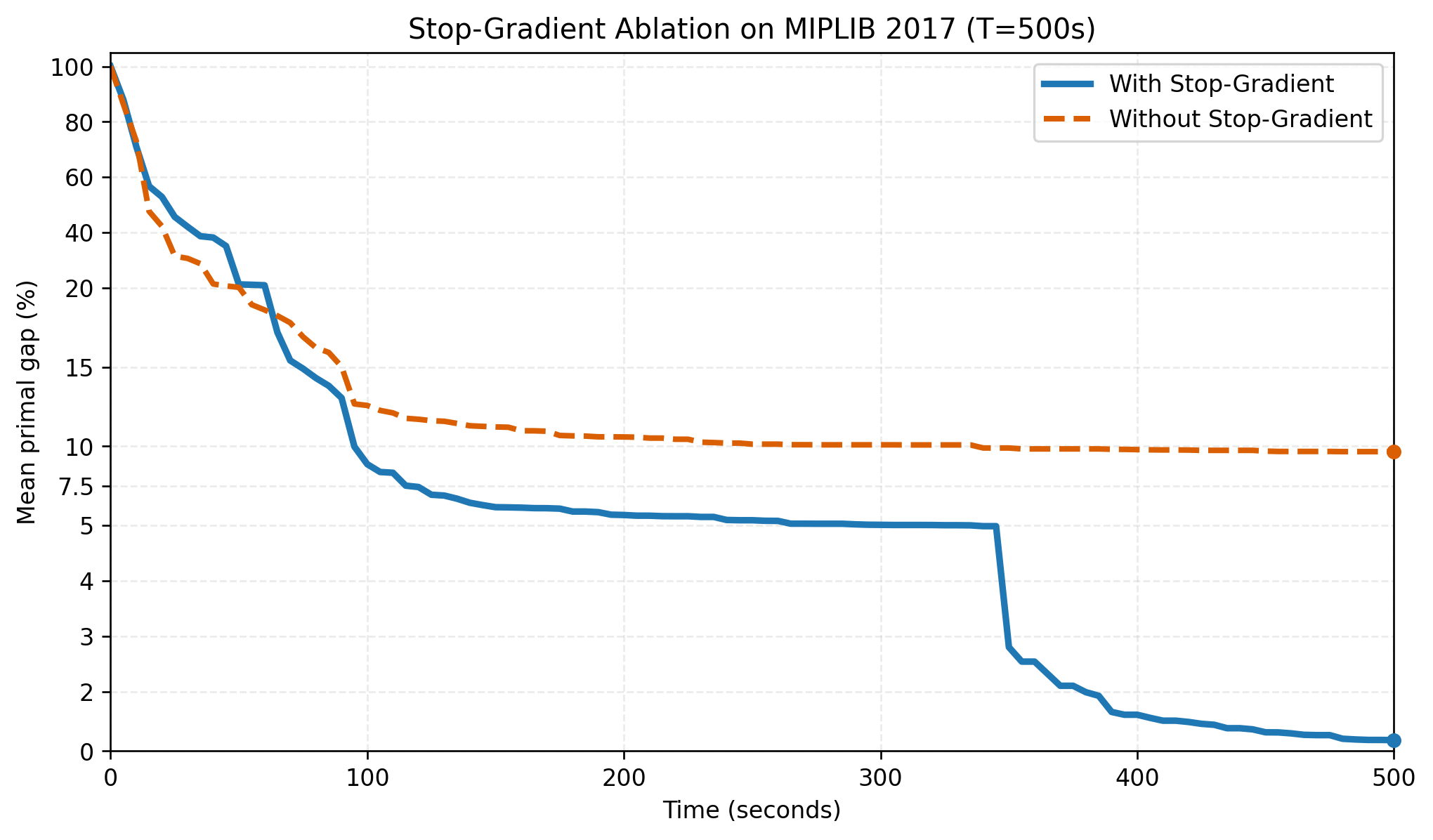}\\
    {\small (b) MIPLIB 2017}
  \end{minipage}\hfill
  \begin{minipage}[t]{0.32\linewidth}
    \centering
    \includegraphics[width=\linewidth]{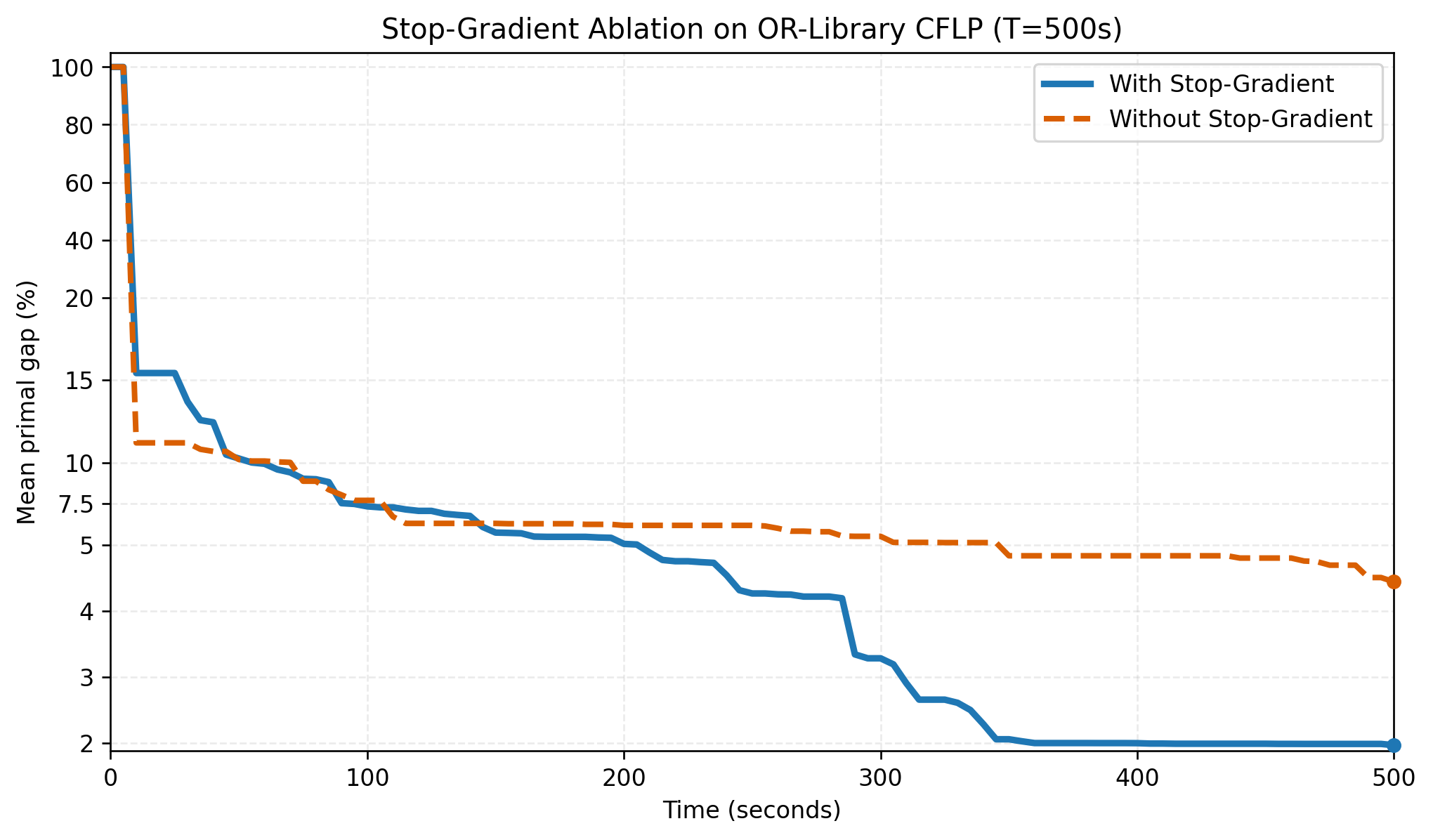}\\
    {\small (c) OR-Library CFLP}
  \end{minipage}
  \caption{Mean primal-gap trajectories for the stop-gradient ablation.
  The with-stop-gradient variant uses Eq.~(15);
  the without-stop-gradient variant allows the selection BCE to update
  the sensitivity head.}
  \label{fig:stop_gradient_gap_curves}
\end{figure*}

\FloatBarrier

Figure~\ref{fig:stop_gradient_gap_curves} gives the trajectory view of
the same ablation. The two variants can make similar early progress,
especially on SC, but the detached variant keeps reducing the gap after
the no-stop-gradient variant begins to flatten. This late-budget
separation is clearest on MIPLIB and CFLP. Together with
Table~\ref{tab:stop_gradient_mse_ablation}, this points to the same
failure mode: without stop-gradient, the sensitivity branch drifts away
from the structural tightening target, and the resulting costs are less
useful for choosing repairable neighborhoods.

\subsection{Constraint-violation magnitudes}
\label{app:ablation-cs}

Table~\ref{tab:cv_ablation} reports the row-normalized violation at the probability-weighted point before SCIP repair,
aggregated over every LNS iteration on the MIPLIB test cohort.

\begin{table}[!htbp]
 \caption{MIPLIB~2017 constraint-violation ablation
 ($\times 10^{-3}$). Values are aggregated over all LNS iterations
 on the MIPLIB test cohort.}
  \centering
  \begin{tabular}{l c c c c}
    \toprule
    Algorithm & Mean & Std & Max & Min \\
    \midrule
    TRAIL-LNS w/o RA      & 3.23 & 6.99 & 33.38 & 0.00 \\
    TRAIL-LNS  & \textbf{1.68} & \textbf{2.24} & \textbf{8.70} & 0.00 \\
    \bottomrule
  \end{tabular}
  \label{tab:cv_ablation}
\end{table}

Table~\ref{tab:cv_ablation} compares the distribution of constraint-violation magnitudes for TRAIL-LNS w/o RA and TRAIL-LNS over all MIPLIB LNS iterations. Relative to TRAIL-LNS w/o RA, TRAIL-LNS reduces the mean from $3.23$ to $1.68$ ($48\%$), the standard deviation from $6.99$ to $2.24$ ($68\%$), and the maximum from $33.38$ to $8.70$ ($74\%$), while both methods retain a minimum of zero. This pattern is consistent with constraint-sensitivity re-weighting favoring lower pre-repair violations on the tested MIPLIB cohort, although the table alone does not establish the mechanism beyond this ablation.

\subsection{Repair Time versus the Tightening Score}
\label{app:repair-time}

\begin{figure}[!htbp]
 \centering
 \includegraphics[width=0.8\linewidth]{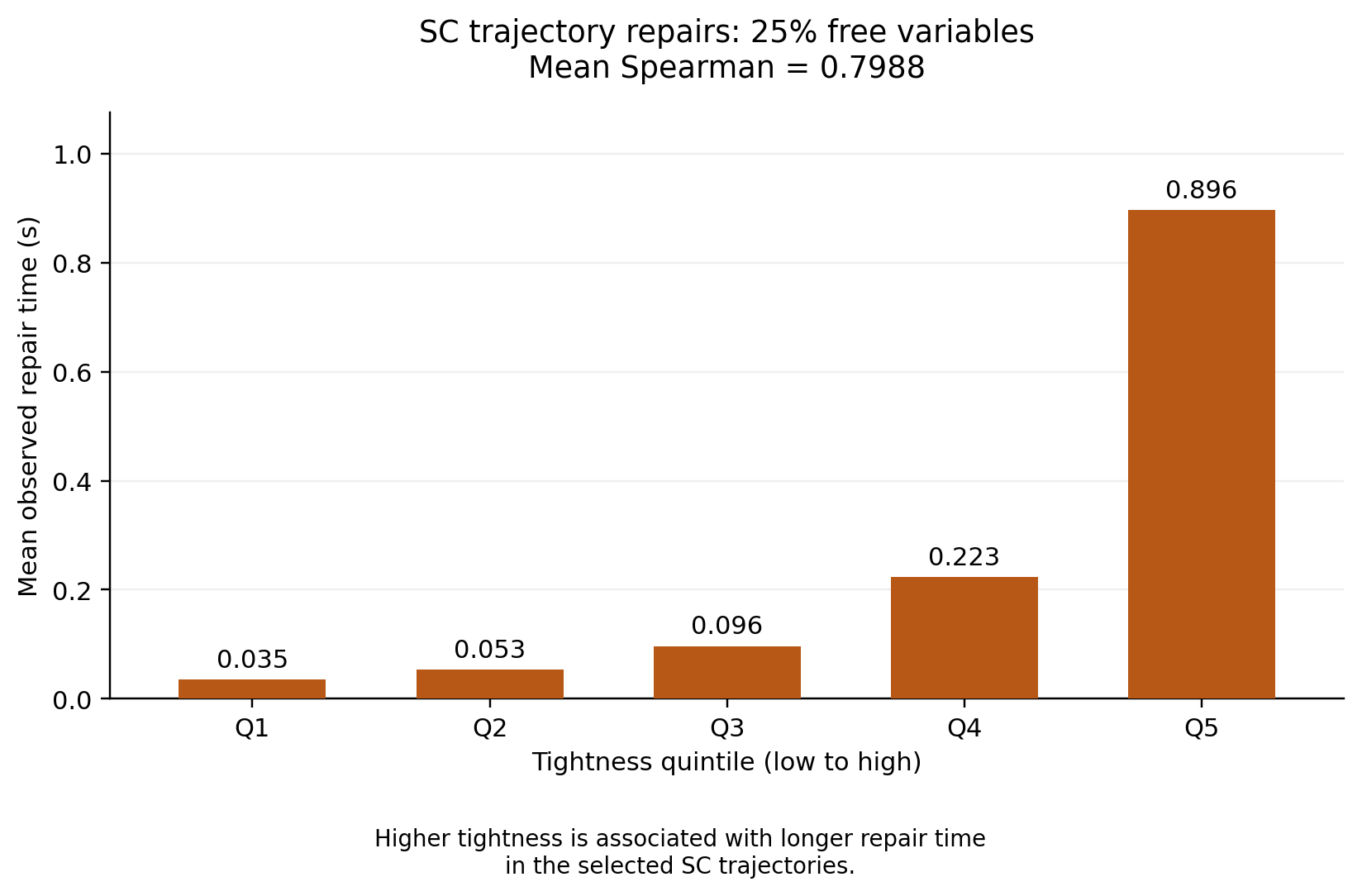}
 {\caption{Mean observed repair time by tightening-score quintile for the repairs with $25\%$ free variables in the SC search trajectories. The title gives the mean Spearman rank correlation.}
 \label{fig:repair-time-trajectory}}
\end{figure}

The tightening score of Eq.~(11) serves as a proxy for repair difficulty. We test this proxy on SC with the neighborhood size fixed at $25\%$ of the binary variables, so that differences in repair time reflect which variables are unfixed rather than how many. In a controlled experiment of $400$ runs and $308{,}952$ repairs, the mean repair time rises monotonically across tightening-score bins, from $0.03$\,s below 4 to $1.20$\,s above 8, a forty-fold increase (Table~\ref{tab:repair-time-bins}). Figure~\ref{fig:repair-time-trajectory} shows the same trend by quintile: for the repairs with $25\%$ free variables in the SC search trajectories, the mean observed repair time rises from $0.035$\,s in the lowest quintile to $0.896$\,s in the highest, and the mean Spearman rank correlation between score and time is $0.80$.

\begin{table}[!htbp]
 \centering
 {\caption{Mean repair time (s) by tightening-score bin in the controlled SC experiment.}
 \label{tab:repair-time-bins}}
 {\begin{tabular}{lcccc}
 \toprule
 Tightening-score bin & $<4$ & $4$--$6$ & $6$--$8$ & $>8$ \\
 \midrule
 Mean repair time (s) & $0.03$ & $0.05$ & $0.20$ & $1.20$ \\
 \bottomrule
 \end{tabular}}
\end{table}

\begin{figure}[!htbp]
 \centering
 \includegraphics[width=0.95\linewidth]{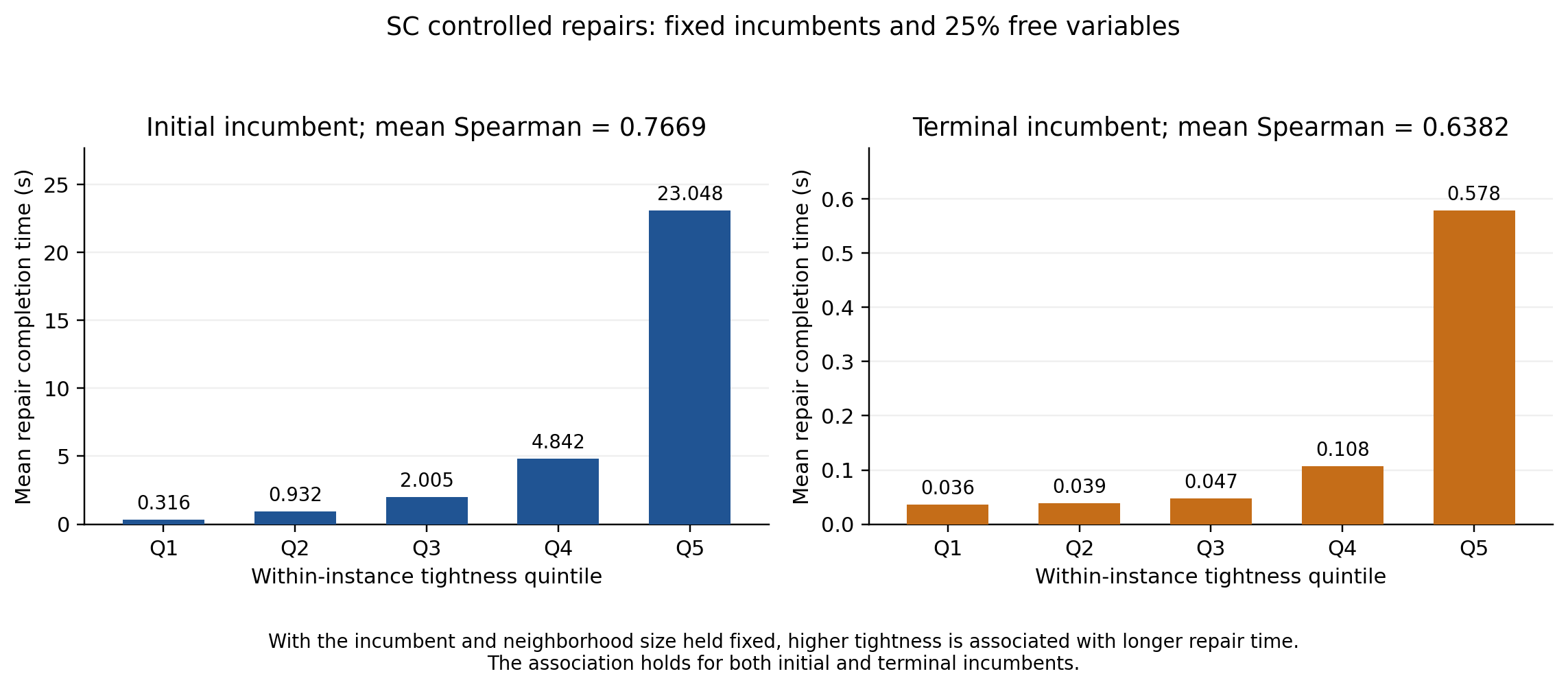}
 {\caption{Mean repair completion time by within-instance tightening-score quintile in the controlled SC experiment, with the incumbent fixed and $25\%$ of the variables free. Left: repairs around the initial incumbent. Right: repairs around the terminal incumbent. Titles give the mean Spearman rank correlation between score and repair time.}
 \label{fig:repair-time-controlled}}
\end{figure}

Figure~\ref{fig:repair-time-controlled} adds a stricter control that also holds the incumbent fixed: an offline experiment frees $25\%$ of the binary variables around either the initial or the terminal incumbent of a run. The time increases in every within-instance quintile, from $0.32$\,s to $23.0$\,s around the initial incumbent and from $0.04$\,s to $0.58$\,s around the terminal incumbent, with mean Spearman rank correlations of $0.77$ and $0.64$. Repairs around the initial incumbent are thus costlier and more score-dependent than repairs around the terminal incumbent. These repairs are solved outside the $500$\,s loop and are not cut off at the per-step budget $T_s$ ($15$\,s on SC), which is why a quintile mean can exceed the budget; the times therefore measure the difficulty of the neighborhood itself.

\subsection{Classical LNS and architectural controls}
\label{app:additional-controls}

Table~\ref{tab:additional-controls} compares three alternatives. Among six classical heuristics (RINS, RENS, local branching, DINS, GINS, and ALNS), ALNS performed best. The graph-statistics control replaces the PH descriptors with 12 precomputed features per node, including degree, PageRank, and connected-component features, with the same GCN, loss, data, and parameter count. The five-layer Graph Transformer replaces the GCN with full global softmax attention while retaining PH and repair-aware training.

\begin{table}[!htbp]
 \centering
 {\caption{Mean final primal gap (\%) for the additional controls.}
 \label{tab:additional-controls}}
 {\begin{tabular}{lrrr}
 \toprule
 Method & SC & CFLP & MIPLIB \\
 \midrule
 Classical LNS (best of six) & 25.48 & 3.80 & 7.15 \\
 GCN with fixed graph statistics & 7.07 & 6.50 & 3.29 \\
 Graph Transformer with PH & 10.91 & 8.93 & 3.24 \\
 TRAIL-LNS & \textbf{5.87} & \textbf{2.20} & \textbf{1.82} \\
 \bottomrule
 \end{tabular}}
\end{table}

\end{document}